\documentclass[letterpaper]{article}
\usepackage{aaai2027}

\usepackage[hyphens]{url}
\usepackage{graphicx}
\usepackage{natbib}
\usepackage{caption}
\usepackage{amsmath}
\usepackage{amsfonts}
\usepackage{amssymb}
\usepackage{mathtools}
\usepackage{amsthm}
\usepackage{booktabs}
\usepackage{multirow}
\usepackage{makecell}
\usepackage{tabularx}
\usepackage{colortbl}

\definecolor{headergray}{gray}{0.90}
\definecolor{rowgray}{gray}{0.93}

\title{DiTQ: Timestep-Aware Rotation-Efficient Diffusion Transformers Quantization}
\author{
    Guanru Wang\textsuperscript{\rm 1},
    Yuan Gao\thanks{Corresponding authors.}\textsuperscript{\rm 1},
    Weizhong Zhang\textsuperscript{\rm 2},
    Jin-Gang Yu\textsuperscript{\rm 3},
    Gui-Song Xia\footnotemark[1]\textsuperscript{\rm 1}
}
\affiliations{
    \textsuperscript{\rm 1}School of Artificial Intelligence, Wuhan University\\
    \textsuperscript{\rm 2}School of Data Science, Fudan University\\
    \textsuperscript{\rm 3}School of Automation Science and Engineering, South China University of Technology\\
    2021302111312@whu.edu.cn, ethan.y.gao@gmail.com\\
    weizhongzhang@fudan.edu.cn, jingangyu@scut.edu.cn, guisong.xia@whu.edu.cn
}

\begin{document}

\maketitle

\begin{abstract}
  We aim to alleviate the substantial computational and memory demands of Diffusion Transformers (DiTs) via Post-Training Quantization (PTQ). State-of-the-art PTQ methods typically employ group quantization or \emph{rotation}-based techniques to achieve low-bit quantization; however, directly applying these methods to DiT models introduces novel challenges: 1) the activation/outlier distributions vary significantly across \emph{timesteps}, and 2) \emph{conditional inputs} to the adaptive normalization layers (adaLN) prevent offline rotation \& weight absorption (as the adaLN parameters, $\gamma$ and $\beta$, must be calculated online from these inputs). To address these challenges, we propose a timestep-aware and rotation-efficient Diffusion Transformer Quantization (DiTQ) framework. Concretely, our method performs group quantization by categorizing the channels into groups. To handle the first challenge, we introduce a Timestep-Aware Reordered Grouping (TAG) strategy, which creates timestep-dependent groups for dynamic group-wise quantization. To address the second challenge, we introduce Dynamic-Size Partial Rotation (DSPR), which applies local rotations to selected outlier groups. Empirically, DiTQ improves the FID by 2.42 points over the baseline for DiT-XL/2 under W4A4 quantization on ImageNet 256$\times$256 with 100 denoising steps, while requiring only 2.39\% of the online rotation computation cost of full rotation. Extensive experiments demonstrate the effectiveness and generalizability of our proposed DiTQ framework.
\end{abstract}

\begin{links}
  \link{Code}{https://github.com/Wangguanru1/DiTQ}
\end{links}

\section{Introduction}
\label{sec:intro}

Diffusion Transformers \cite{peebles2023scalable} (DiTs) have achieved remarkable success in generative modeling, offering superior quality and scalability compared to traditional U-Net \cite{unet} architectures. By combining the power of the diffusion process with the long-range modelling capabilities of transformers \cite{attention}, DiTs are able to produce images of impressive fidelity, coherence, and prompt-alignment. For example, PixArt \cite{pixart-alpha,pixart-sigma} and SD3 \cite{SD3}, built on a DiT backbone, can generate 1024-pixel images directly from text prompts and have demonstrated competitive quality and efficiency in the text-to-image domain.

\begin{figure}[t]
  \centering
   \includegraphics[width=0.97\linewidth]{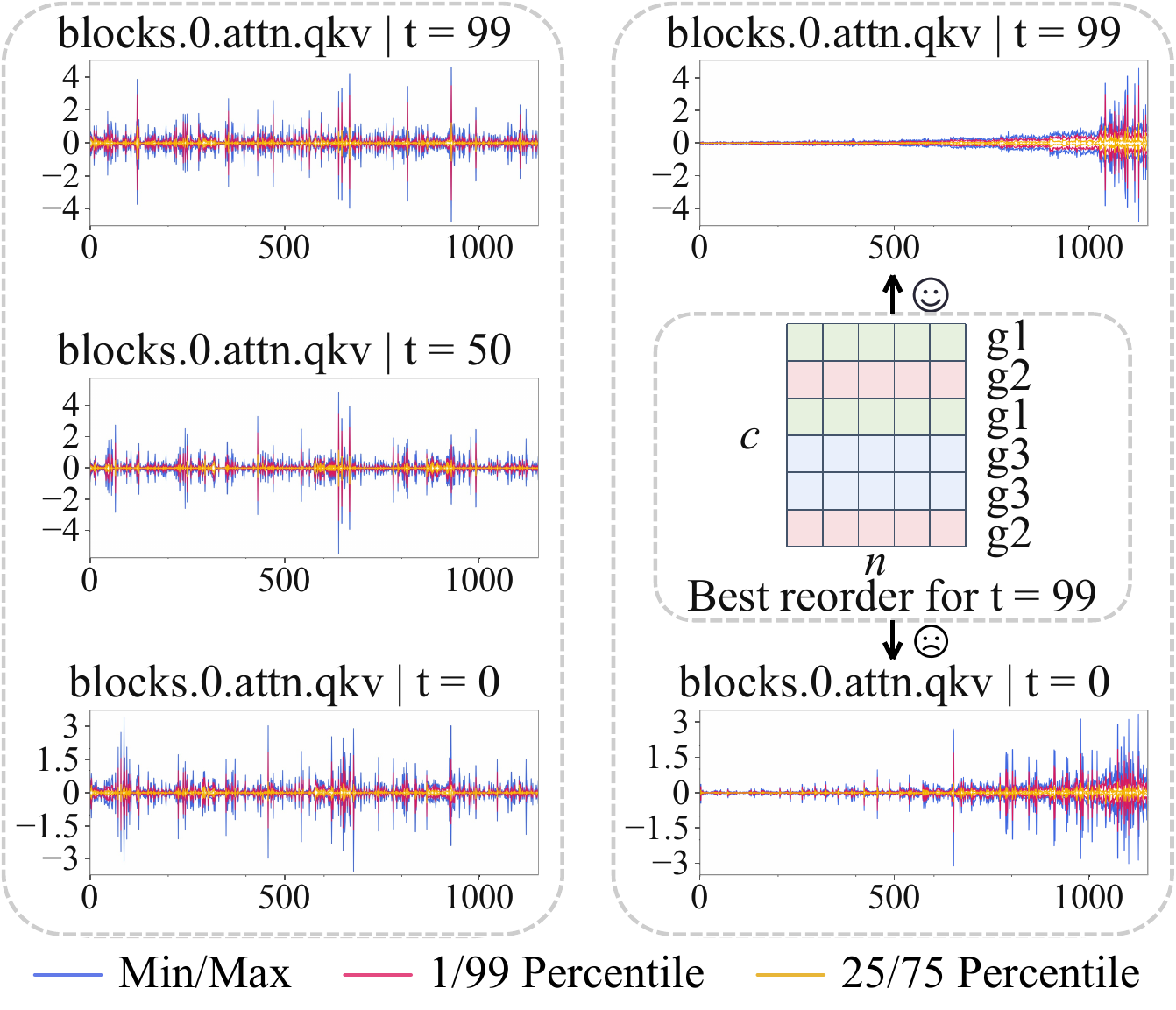}

   \caption{Activation distributions of \texttt{blocks.0.attn.qkv} in DiT-XL/2. The x-axis shows the hidden dimension index, and the y-axis shows the activation value. Outlier locations vary across timesteps.}
   \label{fig:timeshift}
\end{figure}

However, the strength of DiTs comes with significant downsides. Their large number of parameters and the inherently iterative denoising process make inference time-consuming and memory-intensive. To overcome this, model quantization \cite{jacob_quantization}, especially Post-Training Quantization \cite{adaround,wei2022qdrop} (PTQ), stands out: it reduces memory footprint and computational cost by lowering the bit-width of weights and activations without retraining.

Group quantization and rotation-based quantization have recently emerged as two representative approaches for achieving effective low-bit post-training quantization. Group quantization methods \cite{ryu2025dgq,qdit} alleviate large inter-channel variance by partitioning channels into multiple groups, where each group maintains its own quantization scale. Rotation-based quantization methods \cite{quip,quarot,spinquant,hu2025ostquant} introduce orthogonal transformations to suppress activation outliers and align weights more favorably for low-bit representation.

While both techniques have demonstrated state-of-the-art performance, extending them to DiTs presents two key challenges in terms of both accuracy and efficiency:
\begin{itemize}
  \item \textbf{Accuracy}: DiT models exhibit substantial variations in activation distributions across different timesteps, resulting in unstable outlier patterns that lead to decreased accuracy.

  \item \textbf{Efficiency}: DiTs usually employ adaptive Layer Normalization \cite{perez2018film} (adaLN) to integrate conditional inputs. The parameters of these layers ($\gamma$ and $\beta$) must be computed online based on the conditioning information, preventing the offline fusion of rotation matrices into adjacent model weights and thereby increasing inference overhead.
\end{itemize}

To address these challenges, we introduce a timestep-aware and rotation-efficient framework tailored for Diffusion Transformer Quantization (DiTQ), which incorporates a \textbf{Timestep-Aware Reordered Grouping} (TAG) strategy and a \textbf{Dynamic-Size Partial Rotation} (DSPR) design. These two components respectively tackle the temporal and structural distribution shifts in activations and jointly enable efficient and accurate quantization for DiTs.

TAG clusters channels with similar observed activation intervals for each layer and group of adjacent timesteps. At inference, index reordering brings channels with similar extrema into the same group so that they can share a quantization scale. DSPR then applies local Hadamard transforms to selected groups with wide activation ranges. We use the observed outlier counts to adjust how many groups each layer rotates, reducing the cost of the online rotation required after adaLN.

Extensive experiments have been performed on DiT-XL/2 and PixArt-$\alpha$, which demonstrate that the proposed DiTQ maintains high generation quality under low-bit configurations such as W4A4, highlighting its effectiveness and efficiency in DiT quantization. In summary, our contributions are two-fold:
\begin{itemize}
\item We conduct an in-depth analysis of the unique challenges in quantizing DiTs and further examine the limitations of state-of-the-art group quantization and rotation-based quantization methods when applied to DiT quantization.
\item We propose DiTQ, a post-training quantization framework tailored for DiT quantization, which integrates a Timestep-Aware Reordered Grouping strategy and a Dynamic-Size Partial Rotation mechanism. Together, these designs effectively address temporal distribution shifts and dynamic activation outlier patterns, in terms of both accuracy and efficiency.
\end{itemize}

\begin{figure*}[t]
    \centering
    \includegraphics[width=1.00\textwidth]{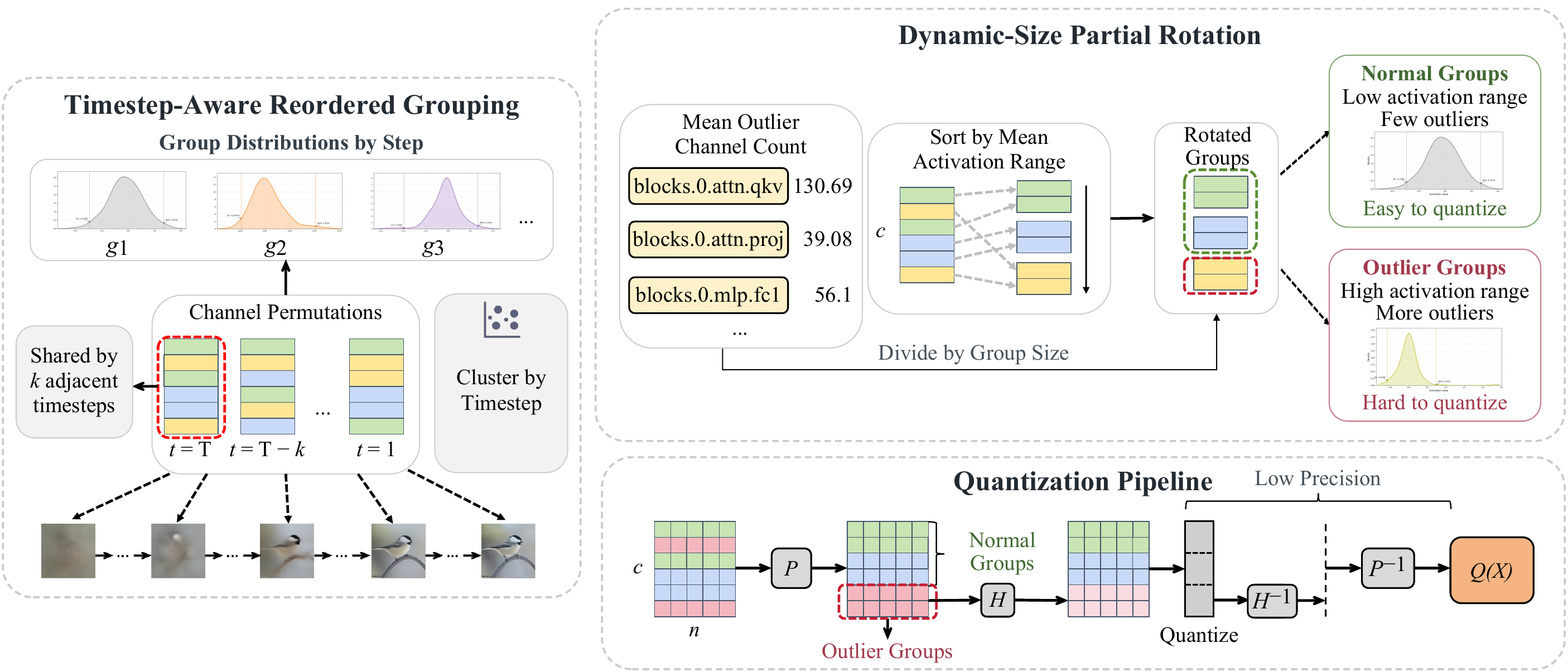}
  \caption{Overview of DiTQ. TAG calibrates channel permutations for each layer and timestep group. DSPR selects a layer-dependent number of outlier groups for online Hadamard rotation before quantization.}
  \label{fig: overview}
\end{figure*}

\section{Related Work}
\label{relatedwork}

\noindent\textbf{Quantization of Diffusion Models.} 
In recent years, increasing efforts have been devoted to the quantization of Diffusion Models \cite{Zeng2025DiffusionMQ,liu2022pd,ptq4dm}. TFMQ-DM \cite{tmpq_dm} introduces an independent temporal information alignment module to enhance temporal consistency under quantization, ensuring that timestep-dependent representations remain coherent across the diffusion process. Building upon this, PTQD \cite{PTQD} decomposes quantization noise into components that are linearly correlated and uncorrelated with the full-precision output, enabling targeted error correction for each component and thereby reducing overall distortion. More recently, research attention has shifted toward quantizing Diffusion Transformer architectures, which pose unique challenges due to their large activation dynamics and timestep-dependent variability. PTQ4DiT \cite{ptq4dit} addresses these issues through Channel-wise Salience Balancing and Spearman’s $\rho$-guided Salience Calibration, complemented by an offline re-parameterization that eliminates inference overhead. Extending these ideas, ViDiT-Q \cite{zhao2024viditq} generalizes quantization strategies to both image and video DiTs by identifying layer- and timestep-sensitive components and applying mixed-precision bit-width allocation. Furthermore, DiTAS \cite{dong2024ditas} employs temporal-aggregated smoothing to suppress channel-wise activation outliers and adopts a layer-wise grid search to optimize the smoothing factor.

\noindent\textbf{Group Quantization.} 
Post-Training Quantization of transformer-based models have increasingly incorporated group-wise quantization strategies to better match heterogeneous activation/weight distributions. For instance, APQ-DM \cite{APQ-DM} introduces a differentiable group assignment strategy that enables distribution-aware dynamic quantization, while the calibration set is selected based on the principle of structural risk minimization. In a further development, IGQ-ViT \cite{IGQ-ViT} online splits activation channels of each input instance into multiple groups---such that each group has more homogeneous statistics. More recently, in the context of diffusion transformer models, Q-DiT \cite{qdit} introduces an automatic quantization granularity allocation, effectively selecting group sizes per layer to address spatial variance in both weights and activations, along with dynamic activation quantization across timesteps. DGQ \cite{ryu2025dgq} uses static range-based channel grouping alongside prompt-specific logarithmic quantization scales. DiTQ adapts channel assignments to timestep-dependent activation statistics, accounting for shifts in which channels carry outliers. This design retains the benefits of group-wise quantization when activation statistics evolve during denoising.

\section{Method}
\label{method}

In this section, we first analyze the unique challenges of DiT quantization. Then, we propose the Timestep-Aware Reordered Grouping strategy and the Dynamic-Size Partial Rotation mechanism to address those two challenges, respectively. Finally, we present our overall quantization pipeline. The overview of our method is shown in Fig.~\ref{fig: overview}.

\subsection{Challenges of DiT Quantization} \label{sec:challenges}

\noindent \textbf{[Accuracy] Timestep-Evolving Activation Distributions.}
One of the main challenges in quantizing DiT models lies in the fact that their activation distributions are strongly influenced by the timestep \cite{PTQD}. Specifically, unlike LLMs where outlier channels tend to remain stable, the left subfigure of Fig.~\ref{fig:timeshift} shows that the outlier behavior in DiTs varies dynamically with the timestep. As a result, using static grouping patterns fails to accurately capture the evolving activation distributions, leading to large quantization errors, e.g., the right subfigure of Fig.~\ref{fig:timeshift} demonstrates that the best grouping patterns for $t = 99$ cannot be directly applied to categorize activations from $t = 0$. Moreover, the quantization parameters (e.g., the scaling factors) derived from one timestep may no longer be optimal at another. \textbf{Therefore, both the grouping patterns and the quantization parameters should be specifically determined for each timestep}.

\noindent \textbf{[Efficiency] Inequivalence of offline rotation in adaLN of DiT.}
Rotation-based quantization uses orthogonal transformations to suppress activation outliers \cite{quarot}. Let $\mathbf{X}$ be the input, $\mathbf{W}$ the subsequent linear weight, and $\mathbf{R}$ an orthogonal rotation. After folding the static channel-wise gain of RMSNorm \cite{rmsnorm} into $\mathbf{W}$, its non-affine core is rotation equivariant: $\operatorname{RMSNorm}(\mathbf{X}\mathbf{R}^{\top})=\operatorname{RMSNorm}(\mathbf{X})\mathbf{R}^{\top}$. Thus, the rotations can be absorbed into adjacent static weights without online computation.

However, adaLN does not generally preserve this rotation equivalence. Let $D_{\gamma(\mathbf{C})}=\operatorname{diag}(\gamma(\mathbf{C}))$, and let $B_{\beta(\mathbf{C})}$ denote the conditional bias broadcast along the token dimension. Following
\[
\operatorname{adaLN}(\mathbf{X},\mathbf{C})
=\operatorname{LN}(\mathbf{X})D_{\gamma(\mathbf{C})}+B_{\beta(\mathbf{C})},
\]
we have
\begin{equation}
\begin{aligned}
\operatorname{adaLN}(\mathbf{X},\mathbf{C})\mathbf{W}
 &=\operatorname{adaLN}(\mathbf{X},\mathbf{C})
   \mathbf{R}^{\top}\mathbf{R}\mathbf{W} \\
 &=\operatorname{adaLN}(\mathbf{X}\mathbf{R}^{\top},\mathbf{C})
   \mathbf{R}\mathbf{W} \\
 &\quad+\Delta(\mathbf{X},\mathbf{C},\mathbf{R})
   \mathbf{R}\mathbf{W},
\end{aligned}
\label{eq:adaln-residual}
\end{equation}
where
\[
\begin{aligned}
\Delta(\mathbf{X},\mathbf{C},\mathbf{R})
 &\coloneqq \operatorname{adaLN}(\mathbf{X},\mathbf{C})\mathbf{R}^{\top}
 -\operatorname{adaLN}(\mathbf{X}\mathbf{R}^{\top},\mathbf{C}) \\
 &=\operatorname{LN}(\mathbf{X})D_{\gamma(\mathbf{C})}\mathbf{R}^{\top}
 -\operatorname{LN}(\mathbf{X}\mathbf{R}^{\top})D_{\gamma(\mathbf{C})} \\
 &\quad+B_{\beta(\mathbf{C})}(\mathbf{R}^{\top}-\mathbf{I}).
\end{aligned}
\]
For a general orthogonal matrix $\mathbf{R}$, $\Delta(\mathbf{X},\mathbf{C},\mathbf{R})\neq 0$: LayerNorm is not equivariant to an arbitrary channel rotation, the channel-wise conditional scaling generally does not commute with $\mathbf{R}$, and the conditional bias is not rotation invariant. Consequently,
\[
\operatorname{adaLN}(\mathbf{X},\mathbf{C})\mathbf{W}
\neq\operatorname{adaLN}(\mathbf{X}\mathbf{R}^{\top},\mathbf{C})
\mathbf{R}\mathbf{W}.
\]
Thus, the activation-side rotation must generally be online: unlike the static RMSNorm gain, condition-dependent $\gamma(\mathbf{C})$ and $\beta(\mathbf{C})$ cannot be absorbed into fixed weights.

\begin{figure}[t]
  \centering
  \includegraphics[width=0.96\columnwidth]{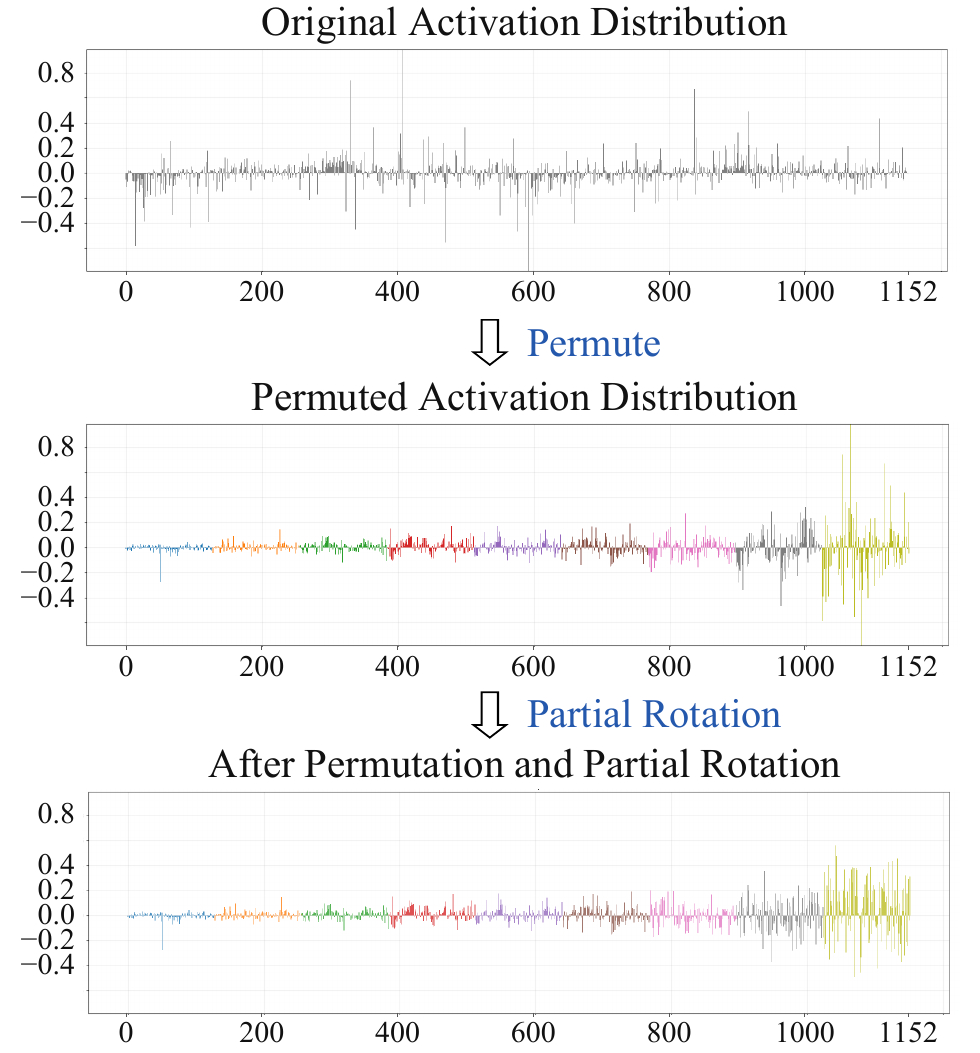}
  \caption{The overall workflow of our method for handling activations, where different colors represent different quantization groups.}
  \label{fig:pipeline}
\end{figure}

\subsection{Timestep-Aware Reordered Grouping} \label{sec:grouping}
We reorder channels with similar activation extrema into contiguous groups. Each group can then share a scale fitted to a narrower interval. TAG calibrates these permutations offline and uses them to reorder activations before online group-wise quantization.

\noindent\textbf{Offline calibration and clustering.}
For each sampling configuration, we generate denoising trajectories for 128 calibration samples and record the inputs and outputs of each layer at every timestep. For each layer at timestep $t$, TAG represents channel $i$ by its observed activation extrema:

\begin{align}
\mathbf{f}_i = [\mathrm{min}(x_i^t), \ \mathrm{max}(x_i^t)].
\end{align}
Sorting solely by range width can place channels with equal widths but different extrema in the same group, widening the shared quantization interval. We cluster both endpoints using the following objective with weights $\lambda_1 = 0.3$ and $\lambda_2 = 1.0$.
\begin{align}
\mathcal{L}_{\text{total}} = \mathcal{L}_{\text{dist}} + \lambda_1 \mathcal{L}_{\text{entropy}} + \lambda_2 \mathcal{L}_{\text{bal}},
\end{align}
where $\mathcal{L}_{\text{dist}}$ minimizes distances between channel features and group centroids, $\mathcal{L}_{\text{entropy}}$ encourages near one-hot assignments, and $\mathcal{L}_{\text{bal}}$ penalizes uneven group sizes. We discretize the learned assignments and encode the resulting channel order as a permutation $\mathbf{P}^t \in \mathbb{R}^{C \times C}$ for $C$ channels.

\noindent\textbf{Grouping Quantization with Online Index Reordering.}
During inference, our method performs online group-wise quantization guided by the precomputed timestep-specific reordering indices $\mathbf{P}^t$. We denote the activation tensor at timestep $t$ as $\mathbf{X}^t \in \mathbb{R}^{N \times C}$, with $N$ being the number of tokens and $C$ being the number of channels. At each timestep, $\mathbf{X}^t$ is first reordered along the channel dimension using the learned index reordering sequence: $\tilde{\mathbf{X}}^t = \mathbf{X}^t \mathbf{P}^t$, which dynamically aligns channels exhibiting similar activation statistics within each group\footnote{We note that after group quantization, the activation should be ordered back to perform subsequent-layer computations; this is detailed in the \emph{Overall Quantization Pipeline} subsection.}.

After reordering, we perform dynamic group-wise quantization, where the quantization parameters are adaptively estimated from the current sample’s activation. Specifically, for each group $g$, we calculate the dynamic quantization scale $s_g^t$ and zero-point $z_g^t$ from the group’s activation range at the current timestep:
\begin{align} 
s_g^t = \frac{x^{t}_{g,\max} - x^{t}_{g,\min}}{2^b - 1},
\quad
z_g^t = \mathrm{round}\Big(- \frac{x^{t}_{g,\min}}{s_g^t}\Big)
\end{align}

\noindent\textbf{Reordering cost and sampling configurations.}
We precompute the permutations offline and fuse their application with the preceding layers during inference \cite{Zhao2025PAROAttentionPR}. This fusion avoids a separate data transfer from GPU global memory by changing output write-back addresses. For the 50- and 100-step DiT-XL/2 experiments, we divide the trajectory uniformly into ten groups of adjacent timesteps and reuse the permutation of the largest timestep in each group. These shared permutations reduce storage by exploiting the similarity of activation distributions at neighboring timesteps. When there are fewer than $2^{15}$ channels, we store the permutation as INT16 indices. This requires about 9~MB for DiT-XL/2 on ImageNet 256$\times$256 with 100 steps. The 50- and 100-step DDPM runs use separately calibrated permutations. Changing the sampler, step count, or schedule requires recalibrating $\mathbf{P}^t$ offline, with no model retraining or online clustering.

\subsection{Dynamic-Size Partial Rotation}
As discussed in the \textbf{[Efficiency]} analysis above, a full-channel rotation would require an expensive online matrix multiplication between the activations $\mathbf{X}^t$ and a full orthogonal matrix $\mathbf{R} \in \mathbb{R}^{C \times C}$ at every timestep, where $C$ represents the number of channels. To further improve the efficiency, we perform local rotations only on the groups with the largest activation ranges (i.e., the group where the outliers are most likely to appear).

Layers with more outlier channels generally need more rotated groups. At each layer and timestep, we identify channels containing activations in the top 1\% by absolute magnitude across channels and average the resulting channel counts over timesteps. For a fixed group width $g$, we set the rotation budget to $N=\lceil\text{mean outlier channel count}/g\rceil$. For the \texttt{mlp.fc2} layers of DiT-XL/2, whose outlier channels are more dispersed, we fix the budget at three groups. We rotate the $N$ groups with the largest ranges. Dynamic size refers to the layer-dependent number of rotated groups, while the group width stays fixed.

Following QuaRot \cite{quarot}, we apply the Hadamard matrix (as the rotation matrix) to $N$ outlier groups, which mitigates the activation outliers. We denote the Hadamard matrix for rotation as $H \in \mathbb{R}^{g \times g}$, with $g$ representing the group dimensionality, and rotate each outlier group $X_o^n$, $n \in \{1,\ldots,N\}$, by $X_o^n H$. We leave the remaining groups with small activation ranges unrotated for efficiency.

\noindent\textbf{Acceleration and analysis of Dynamic-Size Partial Rotation overhead.} We note that the outlier groups can be efficiently rotated (i.e., $X_o H$) using the fast kernel following Outlier Suppression \cite{wei2022outlier}. The group rotations can run in parallel. During the online inverse Hadamard computation, since both $Q(X_o)$ and $H^\top$ reside in the integer domain, their matrix multiplication can be further accelerated. To ensure computational equivalence, symmetric quantization is applied to the groups undergoing rotation, while asymmetric quantization is kept for the remaining normal groups.

For DiT-XL/2 on ImageNet 256$\times$256 with 100 sampling steps, DSPR uses 0.064T BOPs per inference. This is 2.39\% of the 2.675T BOPs added by ViDiT-Q's full rotations (Fig.~\ref{fig:hardware}).

\subsection{Overall Quantization Pipeline} \label{sec:overall}
The entire inference process at timestep $t$ can be compactly formulated as:
\begin{align} 
&\text{Outlier groups:} \quad \hat{\mathbf{Y}}^t = Q_{\texttt{sym}}\big(\mathbf{X}^t \mathbf{P}^t \mathbf{H}\big) \mathbf{H}^\top (\mathbf{P}^t)^\top Q(\mathbf{W}) \nonumber \\
&\text{Remaining groups:} \quad \hat{\mathbf{Y}}^t = Q_{\texttt{asym}}\big(\mathbf{X}^t \mathbf{P}^t \big) (\mathbf{P}^t)^\top Q(\mathbf{W}) 
\end{align}
where $\mathbf{P}^t$ denotes the online reordering indices that categorize channels with similar activation ranges into groups, and $\mathbf{H}$ is a partial rotation matrix (i.e., a random $g \times g$ Hadamard matrix, with $g$ denoting the number of channels per group) applied to selected groups for outlier suppression. $Q_{\texttt{sym}}(\cdot)$ and $Q_{\texttt{asym}}(\cdot)$ represent the dynamic group-wise symmetric and asymmetric quantization operators, respectively. 

It is worth noting that the normalization factor $\sqrt{g}$ of the Hadamard matrix with a group size of $g$ will be calculated together with the quantization scaling factor $s$ after matrix multiplication. Therefore, $\mathbf{H}$ becomes an integer matrix containing only $\{1, -1\}$, ensuring both the inverse Hadamard transformation and the inverse index reordering being performed entirely in the integer domain. This facilitates that the entire computation process can be efficiently accelerated using low-bit arithmetic.

\begin{table*}[t!]
\centering
{%
\small
\setlength{\tabcolsep}{3pt}
\begin{tabular}{cccccccc}
\toprule
Model             & \begin{tabular}[c]{@{}c@{}}Bit-width (W/A)\end{tabular} & Method & Size (MB) & FID $\downarrow$ & sFID $\downarrow$ & IS $\uparrow$ & Precision $\uparrow$ \\ \midrule
\multirow{12}{*}{\parbox{2cm}{\centering DiT-XL/2\\ 256$\times$256 \\ (steps = 50)}} & 32/32                                   & FP     & 2698    & 6.02 & 21.77 & 246.24 & 0.7812 \\ \cmidrule{2-8} 
                      
                      & \multirow{5}{*}{8/8}     & PTQ4DiT  &677  &\textbf{5.32}  &20.18  &174.14  &0.7965  \\
                      &                          & Q-DiT   &689 &\underline{5.71} &\textbf{18.68}  &\textbf{266.02}  &\underline{0.813}  \\
                      &                          & ViDiT-Q  &682  &5.78  &19.02  &260.25  &0.8103  \\
                      &                          & DiTAS      &677  &5.83  &19.09  &252.33  &0.8032  \\
                      &                          &  \cellcolor{rowgray}\textbf{Ours}    & \cellcolor{rowgray}686  & \cellcolor{rowgray}5.76  & \cellcolor{rowgray}\underline{18.95}  & \cellcolor{rowgray}\underline{262.56}  & \cellcolor{rowgray}\textbf{0.8134}  \\ \cmidrule{2-8} 
                      
                      & \multirow{5}{*}{4/4}     & PTQ4DiT  & 339  & --  & --  & --  & --  \\
                      &                          & Q-DiT   &347 &33.49 &95.20  &81.45  &0.4861 \\
                      &                          & ViDiT-Q  &344  &\underline{27.43}  &\underline{38.12}  &\underline{106.41}  &\underline{0.5563}  \\
                      &                          & DiTAS      &339  & --  & --  & --  & --  \\
                      &                          &  \cellcolor{rowgray}\textbf{Ours}  & \cellcolor{rowgray}348 & \cellcolor{rowgray}\textbf{23.40}  & \cellcolor{rowgray}\textbf{36.09}  & \cellcolor{rowgray}\textbf{115.72}  & \cellcolor{rowgray}\textbf{0.5850}  \\ \midrule

\multirow{12}{*}{\parbox{2cm}{\centering DiT-XL/2 \\ 256$\times$256 \\ (steps = 100)}}  & 32/32                                   & FP     & 2698     & 5.00 & 19.02 & 274.78 & 0.8149 \\ \cmidrule{2-8} 
                      & \multirow{5}{*}{8/8}     & PTQ4DiT  &677  &6.80  &23.33  &157.46  &0.7607  \\
                      &                          & Q-DiT   &689 &\textbf{6.51} & \textbf{21.29}  &\textbf{246.23}  & \textbf{0.7846}  \\
                      &                          & ViDiT-Q  &682  &6.72  &21.84  &241.76  &0.7819  \\
                      &                          & DiTAS      &677  &7.61  &\underline{21.77}  &223.83  &0.7654  \\
                      &                          &  \cellcolor{rowgray}\textbf{Ours}   & \cellcolor{rowgray}686     & \cellcolor{rowgray}\underline{6.64}  
                      & \cellcolor{rowgray}21.81  & \cellcolor{rowgray}\underline{242.85}  & \cellcolor{rowgray}\underline{0.7834}   \\ \cmidrule{2-8} 
                      
                      & \multirow{5}{*}{4/4}     & PTQ4DiT  &339  &--  &--  &--  &--  \\
                      &                          & Q-DiT   &347 &28.43 &88.30  &93.75  &0.5140  \\
                      &                          & ViDiT-Q  &344  &\underline{18.92}  &\underline{30.28}  &\underline{132.24}  &\underline{0.6137}  \\
                      &                          & DiTAS      &339  &--  &--  &--  &--  \\
                      &                          &  \cellcolor{rowgray}\textbf{Ours}    & \cellcolor{rowgray}348   & \cellcolor{rowgray}\textbf{16.50}  & \cellcolor{rowgray}\textbf{29.12}  & \cellcolor{rowgray}\textbf{142.10} & \cellcolor{rowgray}\textbf{0.6270} \\ \bottomrule

\end{tabular}
}
\caption{The table presents the quantization performance of DiT-XL/2 on ImageNet at resolutions of 256$\times$256. W/A denotes the weight/activation bit widths. Bold and underlined values indicate the best and second-best quantized results by setting. Dashes indicate unreadable outputs.}
\label{tab: 256_performance}
\end{table*}

\section{Experiments}
\label{exp}

\subsection{Experimental Setup}

\noindent\textbf{Class-conditioned Image Generation.}
To evaluate the performance of our model under class-conditional generation, we conduct experiments using DiT-XL/2 models trained on ImageNet \cite{deng2009imagenet} at resolutions of 256$\times$256 and 512$\times$512. For the sampling process, we utilize the DDPM solver \cite{ho2020denoising} with 50 and 100 denoising steps. All samples are generated with Classifier-Free Guidance \cite{classifier-free-guidance}(CFG), where the guidance scale is fixed at 1.5.

For each resolution, we synthesize 10,000 images, which are then evaluated using four standard quantitative metrics: Fréchet Inception Distance \cite{heusel2017fid}(FID), spatial FID \cite{nash2021sfid}(sFID), Inception Score \cite{salimans2016is}(IS), and Precision. All metrics are computed using the ADM evaluation toolkit \cite{adm}.

\noindent\textbf{Text-to-Image Generation.}
We further assess our model on text-to-image synthesis using both PixArt-$\alpha$-512 and FLUX.1-schnell. For PixArt-$\alpha$, image samples are produced with the 20-step DPM solver \cite{dpm-solver} under a CFG scale of 4.5, with evaluations conducted on 1,024 text prompts sampled from MS-COCO \cite{coco}. To verify the scalability of our method, we further extend our experiments to FLUX.1-schnell \cite{labs2025flux1kontextflowmatching} using the MJHQ-30K \cite{li2024playground} benchmark, where 1000 prompts are randomly sampled from each category (totaling 10,000 prompts) for testing. In line with prior works, we adopt three widely used metrics: FID to evaluate visual fidelity, CLIPScore \cite{clipscore} for text-image semantic consistency, and ImageReward (IR) \cite{imagereward} to approximate human perceptual preference. Specifically, the FID score of our quantized model is calculated relative to the images generated by the full-precision baseline.

\noindent\textbf{Quantization Configurations.}
Our experiments are conducted under multiple quantization configurations. In all cases, we employ uniform asymmetric channel-wise quantization for weights and group-wise quantization for activation. We use symmetric quantization for groups with outlier activation values, and asymmetric quantization for the remaining groups. The weight tensors are quantized offline prior to inference, while activation quantization is performed dynamically during runtime. Specifically, since there are no components that alter activations between \texttt{attn.v} and \texttt{attn.proj}, we follow QuaRot by adopting the same approach of offline fusion of the full rotation matrix.

\noindent\textbf{Baselines.}
We compare against PTQ4DiT, Q-DiT, ViDiT-Q, and DiTAS in their original quantization settings, and against SVDQuant \cite{li2024svdquant} on FLUX.1-schnell. PTQ4DiT and DiTAS rescale activation channels to mitigate outliers, Q-DiT searches for group sizes and uses dynamic quantization, and ViDiT-Q uses full rotations. SVDQuant uses a low-rank branch to absorb outliers transferred from activations to weights.

\subsection{Main Results}

\noindent\textbf{Class-conditioned Image Generation.}
On ImageNet 256$\times$256 (Table~\ref{tab: 256_performance}), DiTQ leads the W4A4 baselines at both sampling lengths. PTQ4DiT and DiTAS fail to produce readable images at W4A4. At 100 steps, DiTQ improves FID by 11.93 points over Q-DiT and 2.42 over ViDiT-Q, and improves IS by 48.35 and 9.86 points, respectively. At W8A8, DiTQ achieves sFID of 18.95 and 21.81 at 50 and 100 steps, respectively. Q-DiT uses finer-grained weight quantization and achieves lower FID and sFID in both cases. DiTQ also leads the W4A4 baselines on all four metrics at 512$\times$512 resolution (Table~\ref{tab:512}). At 100 steps it improves FID from 40.72 to 32.45 and sFID from 102.26 to 32.40 over Q-DiT.

\begin{table}[t]
\centering
\small
\setlength{\tabcolsep}{2pt}
\begin{tabular}{cccccc}
\toprule 
Timesteps & Method & FID $\downarrow$ & sFID $\downarrow$ & IS $\uparrow$ & Precision $\uparrow$ \\
\midrule
\multirow{6}{*}{100}
& FP32 & 6.55 & 20.6 & 232.74 & 0.8317 \\  \cmidrule(l){2-6}
& PTQ4DiT & -- & -- & -- & -- \\
& Q-DiT & \underline{40.72} & \underline{102.26} & \underline{54.37} & \underline{0.5392} \\
& ViDiT-Q & 44.72 & 102.43 & 52.28 & 0.5228 \\
& DiTAS & -- & -- & -- & -- \\
&  \cellcolor{rowgray}\textbf{Ours} &  \cellcolor{rowgray}\textbf{32.45} &  \cellcolor{rowgray}\textbf{32.40} &  \cellcolor{rowgray}\textbf{85.49} &  \cellcolor{rowgray}\textbf{0.6536} \\
\midrule
\multirow{6}{*}{50}
& FP32 & 7.91 & 23.01 & 214.85 & 0.7974 \\  \cmidrule(l){2-6}
& PTQ4DiT & -- & -- & -- & -- \\
& Q-DiT & \underline{47.35} & \underline{108.08} & \underline{48.51} & \underline{0.5035} \\
& ViDiT-Q & 55.27 & 125.74 & 40.52 & 0.4810 \\
& DiTAS & -- & -- & -- & -- \\
&  \cellcolor{rowgray}\textbf{Ours} &  \cellcolor{rowgray}\textbf{44.87} &  \cellcolor{rowgray}\textbf{40.89} &  \cellcolor{rowgray}\textbf{66.06} &  \cellcolor{rowgray}\textbf{0.5767} \\
\bottomrule
\end{tabular}
\caption{Quantization performance under low-bit settings. W4A4 results for DiT-XL/2 on ImageNet 512$\times$512 with 50 and 100 sampling steps. ``-'' indicates that the method fails to generate readable images.}
\label{tab:512}
\end{table}

\noindent\textbf{Text-to-Image Generation.}
Table~\ref{tab:pixart} presents the results of the text-to-image generation experiments. Under the W4A4 setting on PixArt-$\alpha$, our method outperforms all comparison methods and achieves the best results across all metrics, reducing the FID score by 17.59 compared to ViDiT-Q. Furthermore, on the advanced FLUX.1-schnell model, our approach demonstrates superior generation quality; it achieves an ImageReward of 1.01, outperforming the state-of-the-art SVDQuant, while also achieving a higher CLIPScore. SVDQuant obtains the lower FID (46.31 versus 49.82).

\begin{table}[t]
\centering
\small
\setlength{\tabcolsep}{2pt}
\begin{tabular}{cccccc}
\toprule
Model & \begin{tabular}[c]{@{}c@{}}Bit-width\\(W/A)\end{tabular} & Method & FID $\downarrow$ & CLIP $\uparrow$ & IR $\uparrow$ \\

\midrule
\multirow{7}{*}{\shortstack{PixArt-$\alpha$ \\ (20 steps)}}
& 16/16 & FP16 & -- & 0.254 & 0.793 \\
\cmidrule(l){2-6}
& \multirow{3}{*}{4/8} & Q-DiT & \underline{39.96} & \underline{0.255} & \underline{0.836} \\
& & ViDiT-Q & 51.11 & 0.251 & 0.712 \\
& &  \cellcolor{rowgray}\textbf{Ours} &  \cellcolor{rowgray}\textbf{39.58} &  \cellcolor{rowgray}\textbf{0.256} &  \cellcolor{rowgray}\textbf{0.842} \\
\cmidrule(l){2-6}
& \multirow{3}{*}{4/4} & Q-DiT & 146.68 & 0.204 & -1.78 \\
& & ViDiT-Q & \underline{70.63} & \underline{0.247} & \underline{0.5803} \\

& &  \cellcolor{rowgray}\textbf{Ours} &  \cellcolor{rowgray}\textbf{53.04} &  \cellcolor{rowgray}\textbf{0.254} &  \cellcolor{rowgray}\textbf{0.697} \\
\midrule
\multirow{3}{*}{\shortstack{FLUX.1-schnell \\ (4 steps)}}
& 16/16 & FP16 & -- & 0.280 & 0.969 \\
\cmidrule(l){2-6}
& \multirow{2}{*}{4/4} & SVDQuant & \textbf{46.31} & 0.27 & 0.998 \\

& &  \cellcolor{rowgray}\textbf{Ours} &  \cellcolor{rowgray}{49.82} &  \cellcolor{rowgray}\textbf{0.279} &  \cellcolor{rowgray}\textbf{1.01} \\
\bottomrule
\end{tabular}
\caption{Text-to-image generation results for PixArt-$\alpha$ and FLUX.1-schnell under the corresponding quantization settings.}
\label{tab:pixart}
\end{table}

\begin{figure}[t]
  \centering
   \includegraphics[width=\columnwidth]{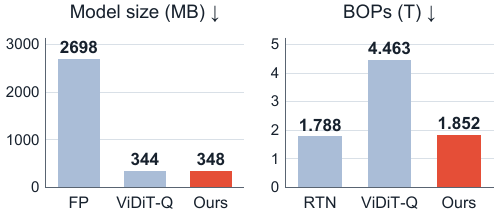}

   \caption{Model size and computation under W4A4 quantization with 100 sampling steps on DiT-XL/2.}
   \label{fig:hardware}
\end{figure}

\noindent\textbf{Model size and computation.}
Under W4A4, DiTQ reduces model size from 2698 to 348~MB, including 9~MB for reordering indices and 0.01~MB for the shared Hadamard matrix. Relative to round-to-nearest quantization, ViDiT-Q adds 2.675T BOPs for full online rotations, whereas DSPR adds 0.064T BOPs (Fig.~\ref{fig:hardware}).

\begin{figure}[t]
  \centering
   \includegraphics[width=0.98\columnwidth]{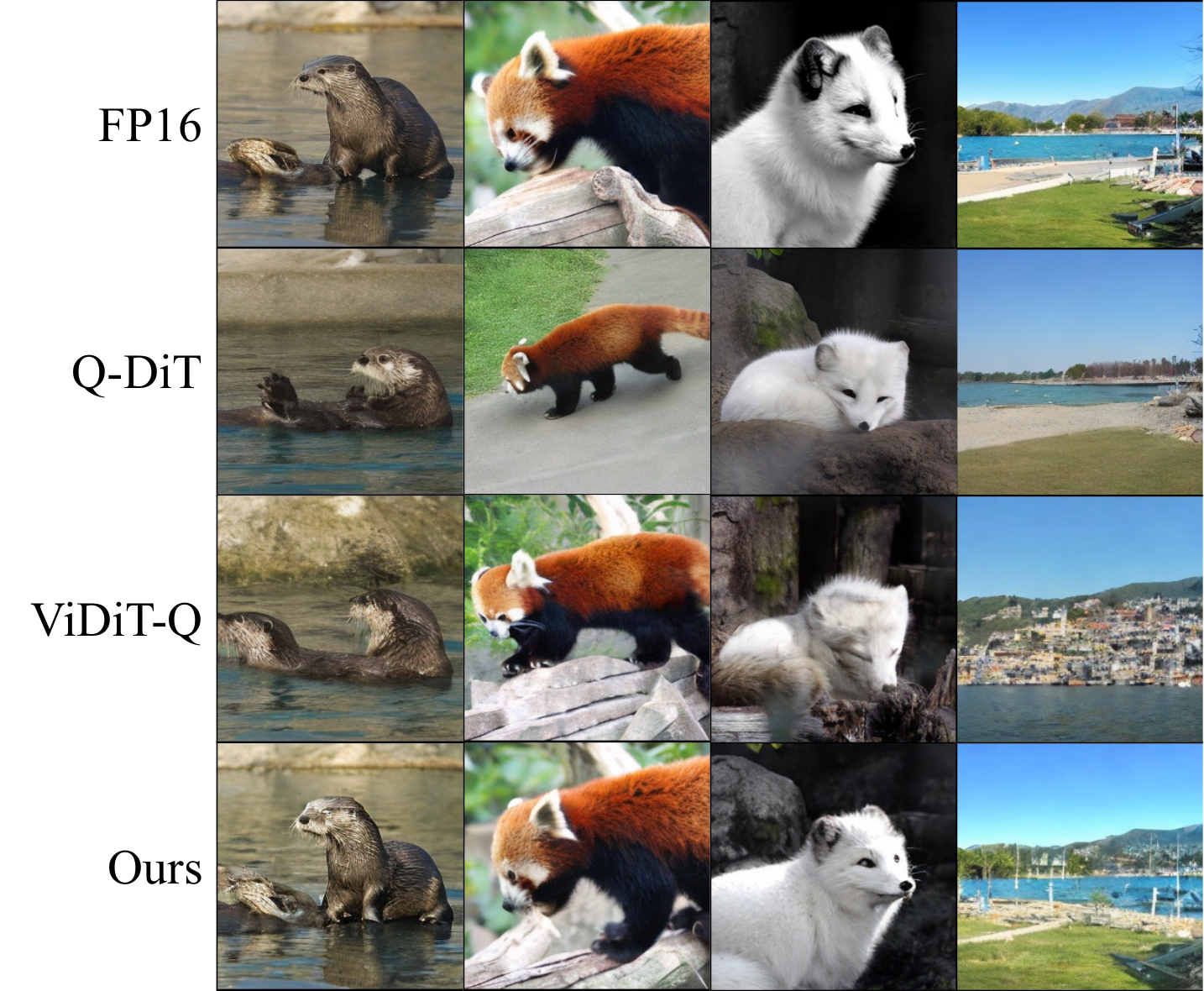}
   \includegraphics[width=0.98\columnwidth]{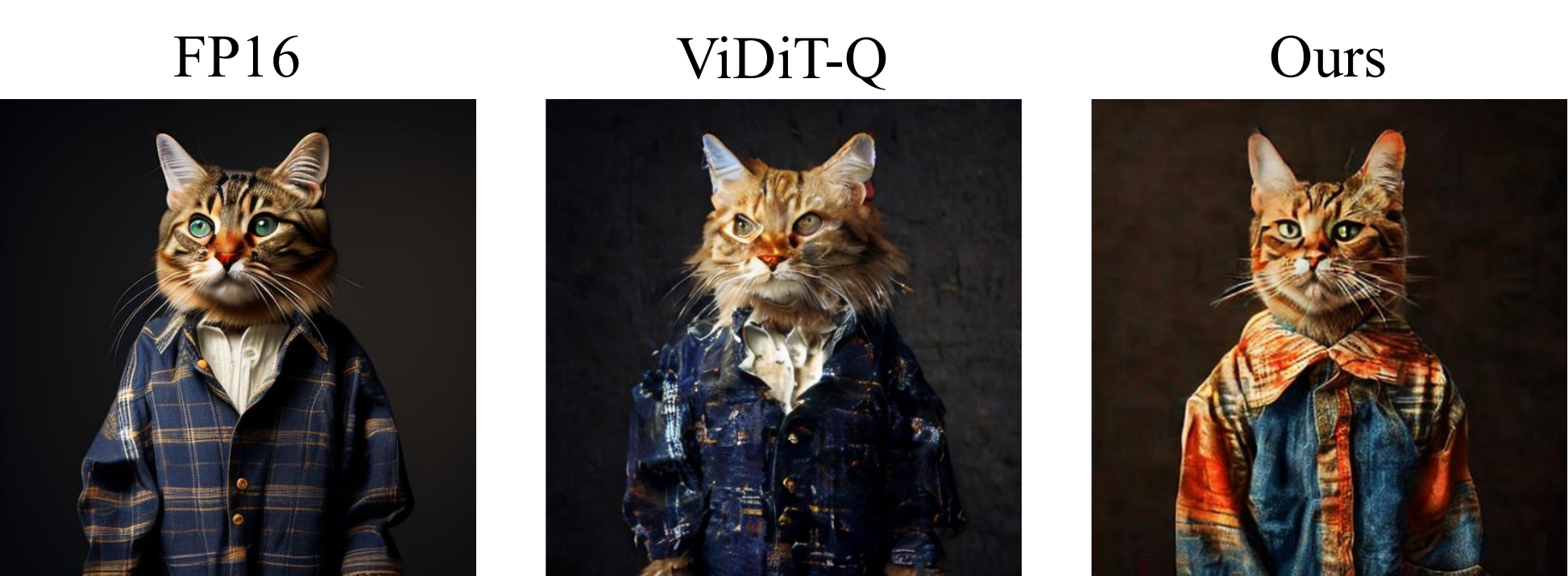}

   \caption{Visualization results of our method and the comparison baselines under the W4A4 setting. For DiT-XL/2 at 256$\times$256 resolution, the class labels are otter, red panda, arctic fox and lake shore, with a CFG scale of 4.0. For PixArt-$\alpha$ at 512$\times$512 resolution, the caption is ``a cat that has a shirt on its back'' and the CFG scale is set to 4.5.}
   \label{fig:onecol}
\end{figure}

\begin{table}[t]
\centering
{%
\small
\setlength{\tabcolsep}{2pt}
\begin{tabular}{lccc}
\toprule
~                     & FID $\downarrow$     & IS $\uparrow$   & Precision $\uparrow$ \\ \midrule
W32A32
&5.00           &274.78         &0.8149                 \\ \midrule
DQ-G128 + GPTQ                                       &36.42             &71.89        &0.4582              \\
+ fixed partial rotation (3 groups)                        &23.56         &111.19      &0.5691                \\

\makecell[l]{\quad + timestep-aware reorder}              & 18.38 & 131.47   & 0.6084   \\ 

\makecell[l]{\quad \quad + Dynamic-Size Partial Rotation}              & \textbf{16.50}  & \textbf{142.10} & \textbf{0.6270}  \\ \bottomrule
\end{tabular}}
\caption{Incremental analysis of individual components in our proposed method under the W4A4 setting. All experimental results are obtained using DiT-XL/2 at a resolution of 256$\times$256 with 100 sampling steps.} 
\label{tab:ablation}
\end{table}

\subsection{Ablation Studies}
\noindent\textbf{Component contributions.}
The W4A4 baseline in Table~\ref{tab:ablation} uses dynamic G128 activation quantization and GPTQ weight quantization. TAG alone concentrates outliers into a few groups. Without rotation, their wide activation ranges yield coarser quantization steps and FID rises from 36.42 to 38.67. DSPR mitigates these extremes through local Hadamard transforms. Adding TAG to DSPR improves FID by 6.62 points (23.12 to 16.50). At a fixed rotation budget, TAG improves FID from 23.56 to 18.38, indicating that the grouping benefit persists with the same rotation policy.

\begin{table}[!t]
\centering
{\small
\setlength{\tabcolsep}{3pt}
\begin{tabular}{@{}ccccc@{}}
\toprule
Timestep groups & FID $\downarrow$ & sFID $\downarrow$ & IS $\uparrow$ & Precision $\uparrow$ \\
\midrule
1 & 29.61 & 39.74 & 96.03 & 0.5361 \\
2 & 24.57 & 37.15 & 112.10 & 0.5745 \\
5 & 23.73 & 36.40 & 115.12 & 0.5781 \\
10 & \textbf{23.40} & \textbf{36.09} & \textbf{115.72} & \textbf{0.5850} \\
50 & 24.04 & 36.64 & 114.71 & 0.5729 \\
\bottomrule
\end{tabular}}
\caption{Timestep grouping ablation on W4A4 DiT-XL/2 with 50 DDPM steps on ImageNet 256$\times$256. The partial rotation policy is fixed.}
\label{tab:timestep_grouping}
\end{table}

\noindent\textbf{Static grouping control.}
Table~\ref{tab:timestep_grouping} compares a single shared permutation (static grouping, as in DGQ) with timestep-dependent permutations at 50 DDPM steps, holding partial rotation and other settings fixed. Increasing the number of timestep groups from one to ten lowers FID from 29.61 to 23.40 and sFID from 39.74 to 36.09. A distinct permutation for each of the 50 timesteps gives 24.04 FID, so sharing permutations across nearby steps preserves generation quality while reducing index storage. Adjacent steps have nearly zero symmetric KL divergence in \texttt{blocks.0.attn.qkv} and \texttt{blocks.0.mlp.fc1}, whereas widely separated steps show larger divergence. This supports sharing permutations locally along the trajectory. The ten-group configuration stores one fifth as many permutations as the per-timestep configuration in this experiment.

\noindent\textbf{Rotation budget.}
To approximate the DSPR budget, we fix three rotated groups per layer, for 336 across four linear layers in each of 28 blocks. In Table~\ref{tab:ablation}, allocating 362 groups by layer with TAG enabled improves FID from 18.38 to 16.50, IS from 131.47 to 142.10, and precision from 0.6084 to 0.6270. The budget rises by 26 groups (7.7\%), with independent group rotations processed in parallel.

\noindent\textbf{Rotation scope.}
The layer-dependent policy allocates more rotations to middle blocks, where the calibration trajectories reveal more outlier channels. The \texttt{mlp.fc2} layers show a different pattern: outliers occur across about 2,086 of the 4,608 channels on average, while activation kurtosis remains comparable to the other layer types. We therefore retain three rotated groups for these layers and use the outlier-based budget for the remaining layer types.

\noindent\textbf{Full-rotation control.}
In the 50-step control, full rotation yields 21.94 FID and 34.29 sFID versus 23.40 FID and 36.09 sFID with DSPR. Under the same grouping and quantization pipeline, DSPR trades a 1.46-point increase in FID for nearly a threefold reduction in additional computation.

\begin{samepage}
\section{Conclusion}
In this paper, we present DiTQ, a timestep-aware and rotation-efficient post-training quantization framework tailored for Diffusion Transformers. We first analyze the unique challenges of DiTs, including timestep-varying activation distributions with unstable outlier patterns, and the inequivalence of offline rotation in adaLN of DiT. To address these issues, our proposed Timestep-Aware Reordered Grouping effectively captures the dynamic activation behavior across timesteps, while the Dynamic-Size Partial Rotation efficiently mitigates outliers through local rotations that are applied only to selected groups. The W4A4 ablations show that timestep-aware grouping is most effective when paired with local rotation, and that allocating rotations by layer improves generation quality at a similar rotation budget.
In future work, we will combine DiTQ with stronger weight quantization methods to further reduce weight quantization error and improve the overall generation performance.

\end{samepage}

\section*{Acknowledgments}
This work was supported by the National Natural \mbox{Science} Foundation of China (62671445), and Xiaomi Young \mbox{Scholars Program}.

\bibliography{example_paper}

@String(CVPR= {IEEE Conf. Comput. Vis. Pattern Recog.})

@String(NIPS= {Adv. Neural Inform. Process. Syst.})

@String(AAAI = {AAAI})

@String(CVPR  = {CVPR})

@String(NIPS  = {NeurIPS})

@inproceedings{
  li2024svdquant,
  title={SVDQuant: Absorbing Outliers by Low-Rank Components for 4-Bit Diffusion Models},
  author={Li, Muyang and Lin, Yujun and Zhang, Zhekai and Cai, Tianle and Li, Xiuyu and Guo, Junxian and Xie, Enze and Meng, Chenlin and Zhu, Jun-Yan and Han, Song},
  booktitle={The Thirteenth International Conference on Learning Representations},
  year={2025}
}

@article{labs2025flux1kontextflowmatching,
  title={{FLUX.1 Kontext}: Flow Matching for In-Context Image Generation and Editing in Latent Space},
  author={Labs, Black Forest and Batifol, Stephen and Blattmann, Andreas and Boesel, Frederic and Consul, Saksham and Diagne, Cyril and Dockhorn, Tim and English, Jack and English, Zion and Esser, Patrick and others},
  journal={arXiv preprint arXiv:2506.15742},
  year={2025}
}

@article{li2024playground,
  title={Playground v2.5: Three insights towards enhancing aesthetic quality in text-to-image generation},
  author={Li, Daiqing and Kamko, Aleks and Akhgari, Ehsan and Sabet, Ali and Xu, Linmiao and Doshi, Suhail},
  journal={arXiv preprint arXiv:2402.17245},
  year={2024}
}

@inproceedings{peebles2023scalable,
  title={Scalable diffusion models with transformers},
  author={Peebles, William and Xie, Saining},
  booktitle={Proceedings of the IEEE/CVF International Conference on Computer Vision},
  pages={4195--4205},
  year={2023}
}

@article{ho2020denoising,
    title={Denoising Diffusion Probabilistic Models},
    author={Jonathan Ho and Ajay Jain and Pieter Abbeel},
    year={2020},
    journal={arXiv preprint arxiv:2006.11239}
}

@article{pixart-alpha,
  title={Pixart-$alpha$: Fast training of diffusion transformer for photorealistic text-to-image synthesis},
  author={Chen, Junsong and Yu, Jincheng and Ge, Chongjian and Yao, Lewei and Xie, Enze and Wu, Yue and Wang, Zhongdao and Kwok, James and Luo, Ping and Lu, Huchuan and others},
  journal={arXiv preprint arXiv:2310.00426},
  year={2023}
}

@inproceedings{pixart-sigma,
  title={Pixart-$\sigma$: Weak-to-strong training of diffusion transformer for 4k text-to-image generation},
  author={Chen, Junsong and Ge, Chongjian and Xie, Enze and Wu, Yue and Yao, Lewei and Ren, Xiaozhe and Wang, Zhongdao and Luo, Ping and Lu, Huchuan and Li, Zhenguo},
  booktitle={European Conference on Computer Vision},
  pages={74--91},
  year={2024},
  organization={Springer}
}

@article{ryu2025dgq,
  title={DGQ: Distribution-Aware Group Quantization for Text-to-Image Diffusion Models},
  author={Ryu, Hyogon and Park, NaHyeon and Shim, Hyunjung},
  journal={arXiv preprint arXiv:2501.04304},
  year={2025}
}

@article{zhao2024viditq,
  title={Vidit-q: Efficient and accurate quantization of diffusion transformers for image and video generation},
  author={Zhao, Tianchen and Fang, Tongcheng and Huang, Haofeng and Liu, Enshu and Wan, Rui and Soedarmadji, Widyadewi and Li, Shiyao and Lin, Zinan and Dai, Guohao and Yan, Shengen and others},
  journal={arXiv preprint arXiv:2406.02540},
  year={2024}
}

@article{spinquant,
  title={SpinQuant--LLM quantization with learned rotations},
  author={Liu, Zechun and Zhao, Changsheng and Fedorov, Igor and Soran, Bilge and Choudhary, Dhruv and Krishnamoorthi, Raghuraman and Chandra, Vikas and Tian, Yuandong and Blankevoort, Tijmen},
  journal={arXiv preprint arXiv:2405.16406},
  year={2024}
}

@inproceedings{jacob_quantization,
  title={Quantization and training of neural networks for efficient integer-arithmetic-only inference},
  author={Jacob, Benoit and Kligys, Skirmantas and Chen, Bo and Zhu, Menglong and Tang, Matthew and Howard, Andrew and Adam, Hartwig and Kalenichenko, Dmitry},
  booktitle={Proceedings of the IEEE conference on computer vision and pattern recognition},
  pages={2704--2713},
  year={2018}
}

@inproceedings{heusel2017fid,
    author = {Heusel, Martin and Ramsauer, Hubert and Unterthiner, Thomas and Nessler, Bernhard and Hochreiter, Sepp},
    title = {GANs trained by a two time-scale update rule converge to a local nash equilibrium},
    year = {2017},
    booktitle = {Proceedings of the 31st International Conference on Neural Information Processing Systems},
    pages = {6629–6640},
    numpages = {12},
}

@inproceedings{deng2009imagenet,
  title={Imagenet: A large-scale hierarchical image database},
  author={Deng, Jia and Dong, Wei and Socher, Richard and Li, Li-Jia and Li, Kai and Fei-Fei, Li},
  booktitle={CVPR},
  year={2009},
}

@inproceedings{coco,
  title={Microsoft coco: Common objects in context},
  author={Lin, Tsung-Yi and Maire, Michael and Belongie, Serge and Hays, James and Perona, Pietro and Ramanan, Deva and Doll{\'a}r, Piotr and Zitnick, C Lawrence},
  booktitle={European conference on computer vision},
  pages={740--755},
  year={2014},
  organization={Springer}
}

@article{classifier-free-guidance,
  title={Classifier-free diffusion guidance},
  author={Ho, Jonathan and Salimans, Tim},
  journal={arXiv preprint arXiv:2207.12598},
  year={2022}
}

@InProceedings{perez2018film,
  title={FiLM: Visual Reasoning with a General Conditioning Layer},
  author={Ethan Perez and Florian Strub and Harm de Vries and Vincent Dumoulin and Aaron C. Courville},
  booktitle={AAAI},
  year={2018}
}

@inproceedings{unet,
  title={U-net: Convolutional networks for biomedical image segmentation},
  author={Ronneberger, Olaf and Fischer, Philipp and Brox, Thomas},
  booktitle={International Conference on Medical image computing and computer-assisted intervention},
  pages={234--241},
  year={2015},
  organization={Springer}
}

@article{tmpq_dm,
  title={TMPQ-DM: Joint Timestep Reduction and Quantization Precision Selection for Efficient Diffusion Models},
  author={Sun, Haojun and Tang, Chen and Wang, Zhi and Meng, Yuan and Ma, Xinzhu and Zhu, Wenwu and others},
  journal={arXiv preprint arXiv:2404.09532},
  year={2024}
}

@inproceedings{ptq4dm,
  title={Post-training quantization on diffusion models},
  author={Shang, Yuzhang and Yuan, Zhihang and Xie, Bin and Wu, Bingzhe and Yan, Yan},
  booktitle={Proceedings of the IEEE/CVF Conference on Computer Vision and Pattern Recognition},
  pages={1972--1981},
  year={2023}
}

@article{qdit,
  title={Q-dit: Accurate post-training quantization for diffusion transformers},
  author={Chen, Lei and Meng, Yuan and Tang, Chen and Ma, Xinzhu and Jiang, Jingyan and Wang, Xin and Wang, Zhi and Zhu, Wenwu},
  journal={arXiv preprint arXiv:2406.17343},
  year={2024}
}

@article{ptq4dit,
  title={PTQ4DiT: Post-training Quantization for Diffusion Transformers},
  author={Wu, Junyi and Wang, Haoxuan and Shang, Yuzhang and Shah, Mubarak and Yan, Yan},
  journal={arXiv preprint arXiv:2405.16005},
  year={2024}
}

@article{quarot,
  title={Quarot: Outlier-free 4-bit inference in rotated llms},
  author={Ashkboos, Saleh and Mohtashami, Amirkeivan and Croci, Maximilian L and Li, Bo and Jaggi, Martin and Alistarh, Dan and Hoefler, Torsten and Hensman, James},
  journal={arXiv preprint arXiv:2404.00456},
  year={2024}
}

@article{dong2024ditas,
  title={DiTAS: Quantizing Diffusion Transformers via Enhanced Activation Smoothing},
  author={Dong, Zhenyuan and Zhang, Sai Qian},
  journal={arXiv preprint arXiv:2409.07756},
  year={2024}
}

@INPROCEEDINGS{APQ-DM,
  author={Wang, Changyuan and Wang, Ziwei and Xu, Xiuwei and Tang, Yansong and Zhou, Jie and Lu, Jiwen},
  booktitle={2024 IEEE/CVF Conference on Computer Vision and Pattern Recognition (CVPR)}, 
  title={Towards Accurate Post-Training Quantization for Diffusion Models}, 
  year={2024},
  pages={16026-16035},
}

@inproceedings{IGQ-ViT,
  title={Instance-aware group quantization for vision transformers},
  author={Moon, Jaehyeon and Kim, Dohyung and Cheon, Junyong and Ham, Bumsub},
  booktitle={Proceedings of the IEEE/CVF Conference on Computer Vision and Pattern Recognition},
  pages={16132--16141},
  year={2024}
}

@article{Zeng2025DiffusionMQ,
  title={Diffusion Model Quantization: A Review},
  author={Zeng, Qian and Hu, Chenggong and Song, Mingli and Song, Jie},
  journal={arXiv preprint arXiv:2505.05215},
  year={2025}
}

@article{salimans2016is,
  title={Improved techniques for training gans},
  author={Salimans, Tim and Goodfellow, Ian and Zaremba, Wojciech and Cheung, Vicki and Radford, Alec and Chen, Xi},
  journal={Advances in neural information processing systems},
  volume={29},
  year={2016}
}

@inproceedings{nash2021sfid,
  title={Generating Images with Sparse Representations},
  author={Nash, Charlie and Menick, Jacob and Dieleman, Sander and Battaglia, Peter},
  booktitle={Proceedings of the 38th International Conference on Machine Learning},
  pages={7958--7968},
  volume={139},
  series={Proceedings of Machine Learning Research},
  publisher={PMLR},
  year={2021}
}

@inproceedings{clipscore,
  title={Clipscore: A reference-free evaluation metric for image captioning},
  author={Hessel, Jack and Holtzman, Ari and Forbes, Maxwell and Le Bras, Ronan and Choi, Yejin},
  booktitle={Proceedings of the 2021 conference on empirical methods in natural language processing},
  pages={7514--7528},
  year={2021}
}

@article{imagereward,
  title={Imagereward: Learning and evaluating human preferences for text-to-image generation},
  author={Xu, Jiazheng and Liu, Xiao and Wu, Yuchen and Tong, Yuxuan and Li, Qinkai and Ding, Ming and Tang, Jie and Dong, Yuxiao},
  journal={Advances in Neural Information Processing Systems},
  volume={36},
  pages={15903--15935},
  year={2023}
}

@inproceedings{dpm-solver,
author = {Lu, Cheng and Zhou, Yuhao and Bao, Fan and Chen, Jianfei and Li, Chongxuan and Zhu, Jun},
title = {DPM-solver: a fast ODE solver for diffusion probabilistic model sampling in around 10 steps},
year = {2022},
booktitle = {Proceedings of the 36th International Conference on Neural Information Processing Systems},
articleno = {418},
numpages = {13},
series = {NIPS '22}
}

@inproceedings{adm,
author = {Dhariwal, Prafulla and Nichol, Alex},
title = {Diffusion models beat GANs on image synthesis},
year = {2021},
booktitle = {Proceedings of the 35th International Conference on Neural Information Processing Systems},
articleno = {672},
numpages = {15},
series = {NIPS '21}
}

@inproceedings{PTQD,
author = {He, Yefei and Liu, Luping and Liu, Jing and Wu, Weijia and Zhou, Hong and Zhuang, Bohan},
title = {PTQD: accurate post-training quantization for diffusion models},
year = {2023},
booktitle = {Proceedings of the 37th International Conference on Neural Information Processing Systems},
articleno = {580},
numpages = {13},
series = {NIPS '23}
}

@inproceedings{hu2025ostquant,
title={{OSTQ}uant: Refining Large Language Model Quantization with Orthogonal and Scaling Transformations for Better Distribution Fitting},
author={Xing Hu and Yuan Cheng and Dawei Yang and Zhixuan Chen and Zukang Xu and Jiangyong Yu and Chen Xu and Zhihang Yuan and Zhe Jiang and Sifan Zhou},
booktitle={The Thirteenth International Conference on Learning Representations},
year={2025},
}

@article{wei2022outlier,
title={Outlier Suppression: Pushing the Limit of Low-bit Transformer Language Models},
author={Wei, Xiuying and Zhang, Yunchen and Zhang, Xiangguo and Gong, Ruihao and Zhang, Shanghang and Zhang, Qi and Yu, Fengwei and Liu, Xianglong},
journal={arXiv preprint arXiv:2209.13325},
year={2022}
}

@article{attention,
  title={Attention is all you need},
  author={Vaswani, Ashish and Shazeer, Noam and Parmar, Niki and Uszkoreit, Jakob and Jones, Llion and Gomez, Aidan N and Kaiser, {\L}ukasz and Polosukhin, Illia},
  journal={Advances in neural information processing systems},
  volume={30},
  year={2017}
}

@inproceedings{SD3,
  title={Scaling rectified flow transformers for high-resolution image synthesis},
  author={Esser, Patrick and Kulal, Sumith and Blattmann, Andreas and Entezari, Rahim and M{\"u}ller, Jonas and Saini, Harry and Levi, Yam and Lorenz, Dominik and Sauer, Axel and Boesel, Frederic and others},
  booktitle={Forty-first international conference on machine learning},
  year={2024}
}

@inproceedings{quip,
author = {Chee, Jerry and Cai, Yaohui and Kuleshov, Volodymyr and De Sa, Christopher},
title = {QuIP: 2-bit quantization of large language models with guarantees},
year = {2023},
booktitle = {Proceedings of the 37th International Conference on Neural Information Processing Systems},
articleno = {196},
numpages = {34},
series = {NIPS '23}
}

@article{Zhao2025PAROAttentionPR,
  title={PAROAttention: Pattern-Aware ReOrdering for Efficient Sparse and Quantized Attention in Visual Generation Models},
  author={Zhao, Tianchen and Hong, Ke and Yang, Xinhao and Xiao, Xuefeng and Li, Huixia and Ling, Feng and Xie, Ruiqi and Chen, Siqi and Zhu, Hongyu and Zhang, Yichong and others},
  journal={arXiv preprint arXiv:2506.16054},
  year={2025}
}

@article{liu2022pd,
  title={PD-Quant: Post-Training Quantization based on Prediction Difference Metric},
  author={Liu, Jiawei and Niu, Lin and Yuan, Zhihang and Yang, Dawei and Wang, Xinggang and Liu, Wenyu},
  journal={arXiv preprint arXiv:2212.07048},
  year={2022}
}

@article{rmsnorm,
  title={Root mean square layer normalization},
  author={Zhang, Biao and Sennrich, Rico},
  journal={Advances in neural information processing systems},
  volume={32},
  year={2019}
}

@inproceedings{adaround,
author = {Nagel, Markus and Amjad, Rana Ali and Van Baalen, Mart and Louizos, Christos and Blankevoort, Tijmen},
title = {Up or down? adaptive rounding for post-training quantization},
year = {2020},
booktitle = {Proceedings of the 37th International Conference on Machine Learning},
articleno = {667},
numpages = {10},
series = {ICML'20}
}

@article{wei2022qdrop,
title={QDrop: Randomly Dropping Quantization for Extremely Low-bit Post-Training Quantization},
author={Wei, Xiuying and Gong, Ruihao and Li, Yuhang and Liu, Xianglong and Yu, Fengwei},
journal={arXiv preprint arXiv:2203.05740},
year={2022}
}

\clearpage
\appendix
\twocolumn[{\vbox to \titlebox{%
  \hsize\textwidth\linewidth\hsize
  \vskip 0.625in
  \centering{\LARGE\bfseries Appendix\par}\vfil}}]
\section{Proof of Efficient Quantized Inference}
\label{sec:proof}

We prove the validity of the formulation for a single outlier group of size $g$:
\begin{align}
\hat{\mathbf{Y}}^t = 
Q\!\big(\mathbf{X}^t_g \mathbf{P}^t_g H_g\big)\,
H_g^\top (\mathbf{P}^t_g)^\top Q(\mathbf{W}_g),
\end{align}
and show that all operations within this group can be executed entirely in the integer domain.

For one outlier group, let $\mathbf{X}^t_g \in \mathbb{R}^{N \times g}$ denote the group-wise activations at timestep $t$, and $\mathbf{W}_g$ the corresponding $g$ input channels of the weight matrix. The matrix $\mathbf{P}^t_g$ is the permutation matrix that reorders these $g$ channels based on their activation magnitudes, satisfying $(\mathbf{P}^t_g)^{-1} = (\mathbf{P}^t_g)^\top$.

The transform $H_g$ is the $g \times g$ Hadamard block used to suppress outliers inside this group. It satisfies the well-known identity
\[
H_g H_g^\top = g I_g,
\]
and the normalized Hadamard matrix is
\[
\widetilde{H}_g = \frac{1}{\sqrt{g}} H_g.
\]

By folding the normalization factor $\sqrt{g}$ of $\widetilde{H}_g$ into the group-wise activation quantization scale $s_g$, the normalized Hadamard transform can be replaced by the integer-valued matrix $H_g$ without altering the effective scaling of the transformed activations. Consequently, all entries of $H_g$ lie in $\{+1, -1\}$, and its inverse in the real domain satisfies
\[
H_g^{-1} = \frac{1}{g} H_g^\top.
\]

During inference, the reordered activations undergo the integer Hadamard transform and quantization:
\[
Z_g = Q(\mathbf{X}^t_g \mathbf{P}^t_g H_g),
\]
where $Z_g$ is an integer matrix. Because both $H_g$ and $\mathbf{P}^t_g$ are integer-valued matrices, the inverse operations $H_g^\top$ and $(\mathbf{P}^t_g)^\top$ involve only integer additions and subtractions. Therefore, the group-wise inverse transformation
\[
Z_g H_g^\top (\mathbf{P}^t_g)^\top
\]
is entirely integer-preserving and can be implemented using low-precision integer arithmetic.

\section{Ablation on Timestep Group Size}
\label{sec:timestep}
\begin{figure}[t]
  \centering
   \includegraphics[width=0.45\columnwidth]{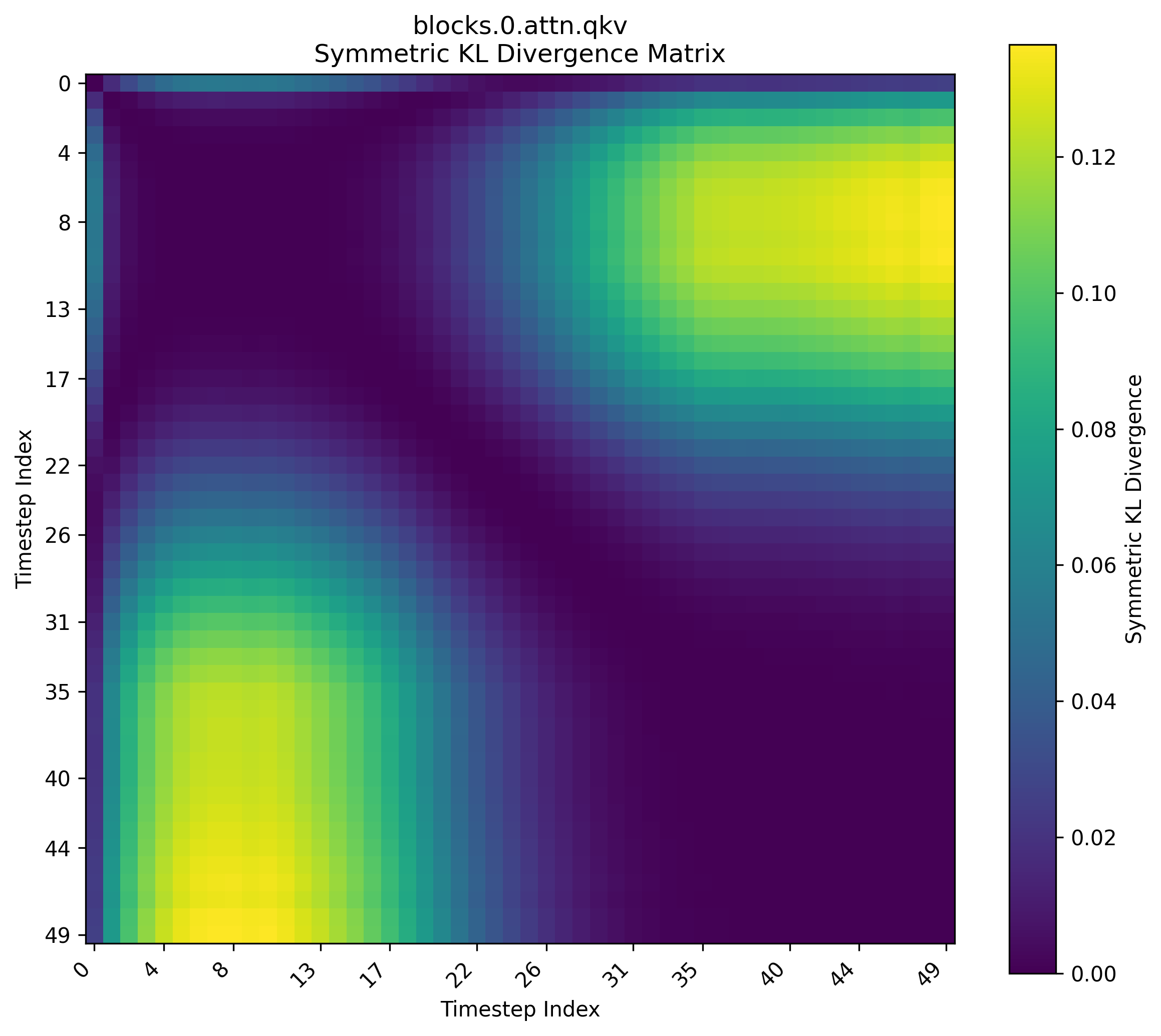}
   \includegraphics[width=0.45\columnwidth]{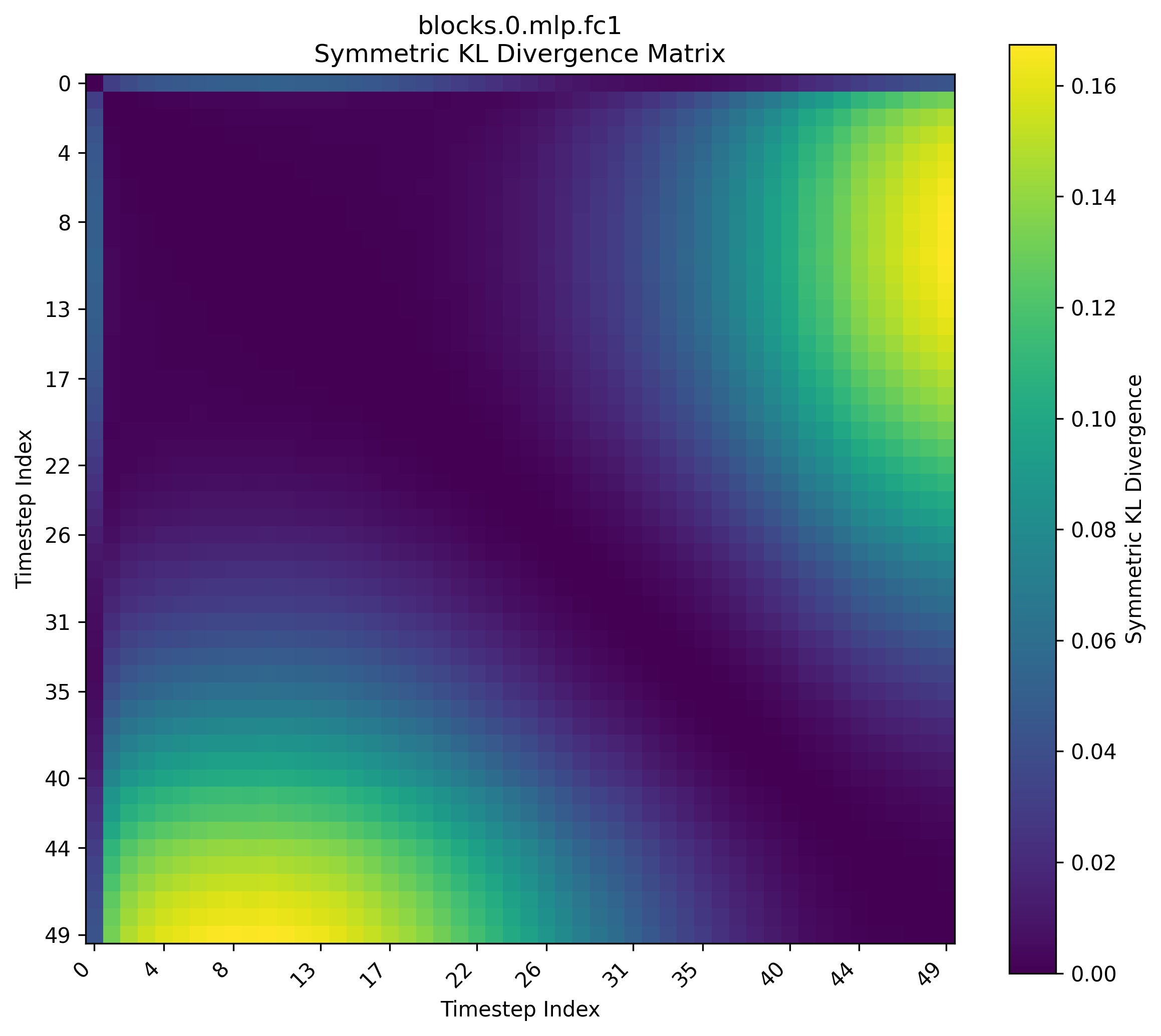}

   \caption{The KL divergence of activations across different timesteps for \texttt{blocks.0.attn.qkv} and \texttt{blocks.0.mlp.fc1} in DiT-XL/2 on ImageNet 256$\times$256 with 50 sampling steps.}
   \label{fig:hot}
\end{figure}
By examining the heatmap of the symmetric KL divergence matrix, we observe that the symmetric KL divergence between adjacent timesteps is very low---nearly zero---indicating that their activation distributions are highly similar. In contrast, timesteps that are farther apart exhibit much higher divergence. This insight motivates us to let adjacent timesteps share the same index reordering sequence.

\setcounter{topnumber}{1} % Keep Table 6 in the right column.
\stepcounter{figure} % Retain the original numbering of Figures 8--12.

\begin{figure}[t]
    \centering
    \includegraphics[width=0.95\columnwidth]{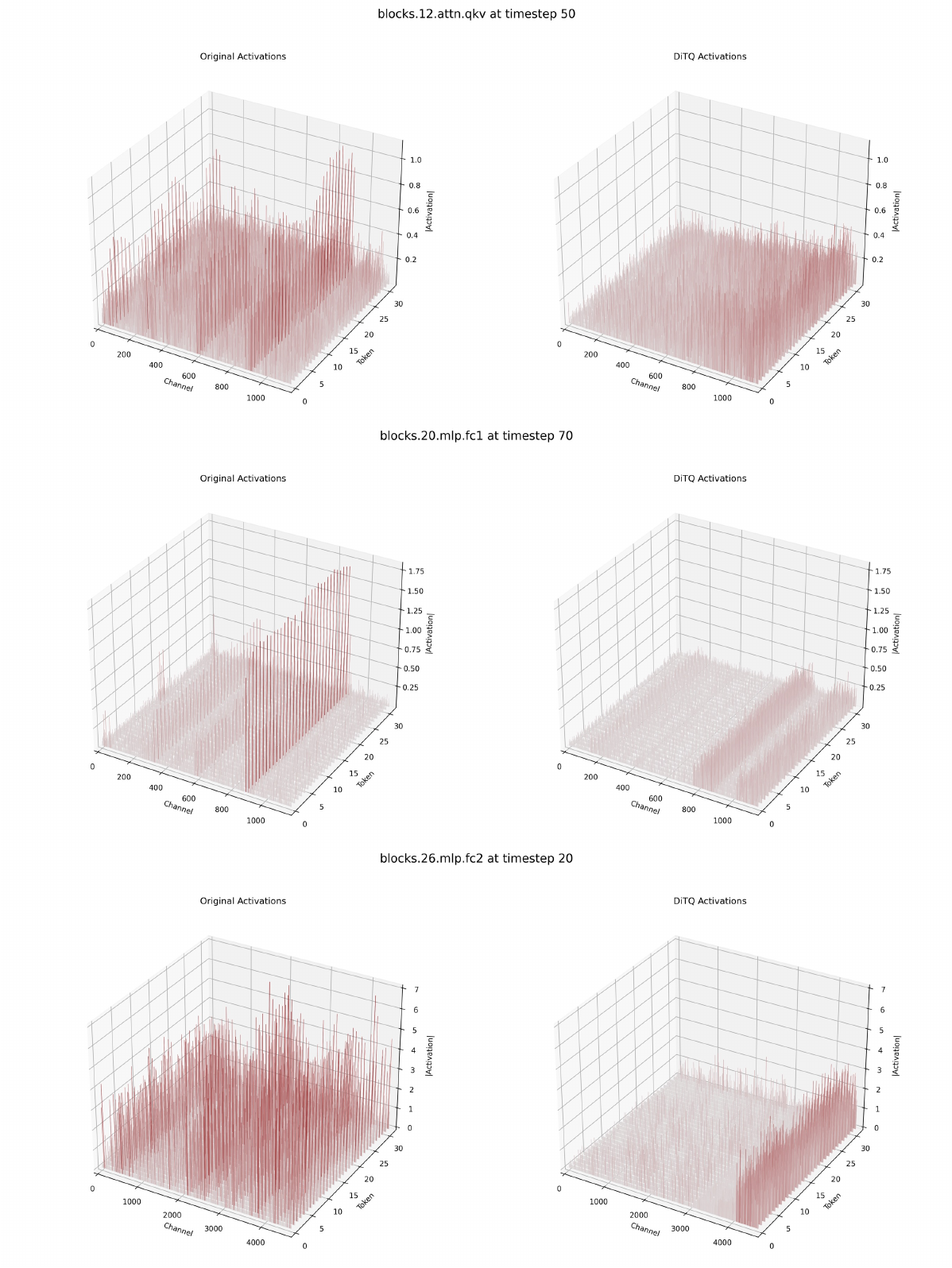}
  \caption{Original activation distributions and the activation distributions after applying DiTQ.}
  \label{fig:3d}
\end{figure}

We evaluate different numbers of uniformly divided timestep groups using DiT-XL/2 on ImageNet 256$\times$256 with 50 sampling steps. For each group, we use the index sequence of its largest timestep as the group’s index sequence. As the number of groups increases from 1 to 10, all metrics gradually improve. However, somewhat unexpectedly, when the number of groups is reduced from 50 to 10 or even 5, the resulting metrics become slightly better than those obtained with 50 groups, as shown in Table~\ref{tab:timestep_grouping} of the main paper.

\section{Comparison with Full Rotation}
We evaluated the results of full rotation using DiT-XL/2 on ImageNet 256$\times$256 with 50 sampling steps. Specifically, we first applied rotation to all groups and then performed group-wise quantization. As shown in Tab.~\ref{tab:fullrotation}, although our method shows a 1.46 increase in FID, the additional computational overhead is reduced by nearly a factor of three compared with full rotation.

\begin{table}[t]
\centering

{
\small
\begin{tabular}{@{}ccccc@{}}
\toprule
Method & FID $\downarrow$ & sFID $\downarrow$ & IS $\uparrow$ & Precision $\uparrow$ \\
\midrule
Full Rotation & 21.94 & 34.29 &  122.77 & 0.5921 \\
Ours & 23.40 & 36.09 & 115.72 & 0.5850 \\
\bottomrule
\end{tabular}}
\caption{Comparison with full rotation.}
\label{tab:fullrotation}
\end{table}

\section{Outlier Groups Configuration}
In line with prior work, we define outlier channels as those whose absolute activation values fall within the top 1\% across all channels. The average number of outlier channels is 414.75 for \texttt{attn.qkv}, 387.86 for \texttt{attn.proj} and 358.40 for \texttt{mlp.fc1}. With a group size of 128, the average number of rotations required per layer is approximately 3. Moreover, We observe that the middle layers exhibit a larger number of outlier channels on average, indicating higher uncertainty in outlier behavior. Therefore, we apply more rotation groups to these layers.

In addition, we found that the number of channels in \texttt{mlp.fc2} that have exhibited outliers is abnormally large. Among the 4,608 channels in total, an average of 2,085.74 channels showed outlier values. However, the overall kurtosis of its activations remains at the same level as other layer types. This indicates that \texttt{mlp.fc2} has a more timestep-random outlier pattern compared to other types of layers. Therefore, to balance efficiency and accuracy, we fix the number of rotation groups to 3 for \texttt{mlp.fc2} to ensure that largest-magnitude outliers can be effectively eliminated.

\newpage
\section{Activation Distributions Comparison}

\label{sec:Visual}
Using DiT-XL/2 on ImageNet 256$\times$256 with 100 sampling steps, we quantitatively measured the original activation distributions and the activation distributions after applying our method. As shown in Fig.~\ref{fig:3d}, we observe that outliers are greatly suppressed, and the activations within each group become more similar.

\section{Additional Visualization Results}
\label{sec:Visualization}

\begin{figure*}[t]
    \centering
    \includegraphics[width=0.95\textwidth]{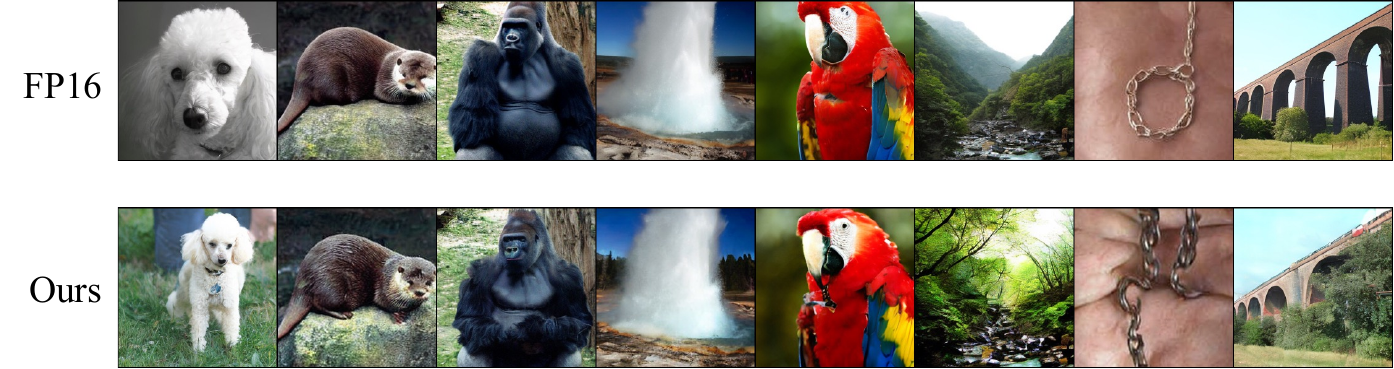}
  \caption{Quantization Performance of DiT-XL/2 on ImageNet 256$\times$256 with W4A4 setting and 50 sampling steps.}
  \label{fig:sup256}
\end{figure*}

\begin{figure*}[t]
    \centering
    \includegraphics[width=0.95\textwidth]{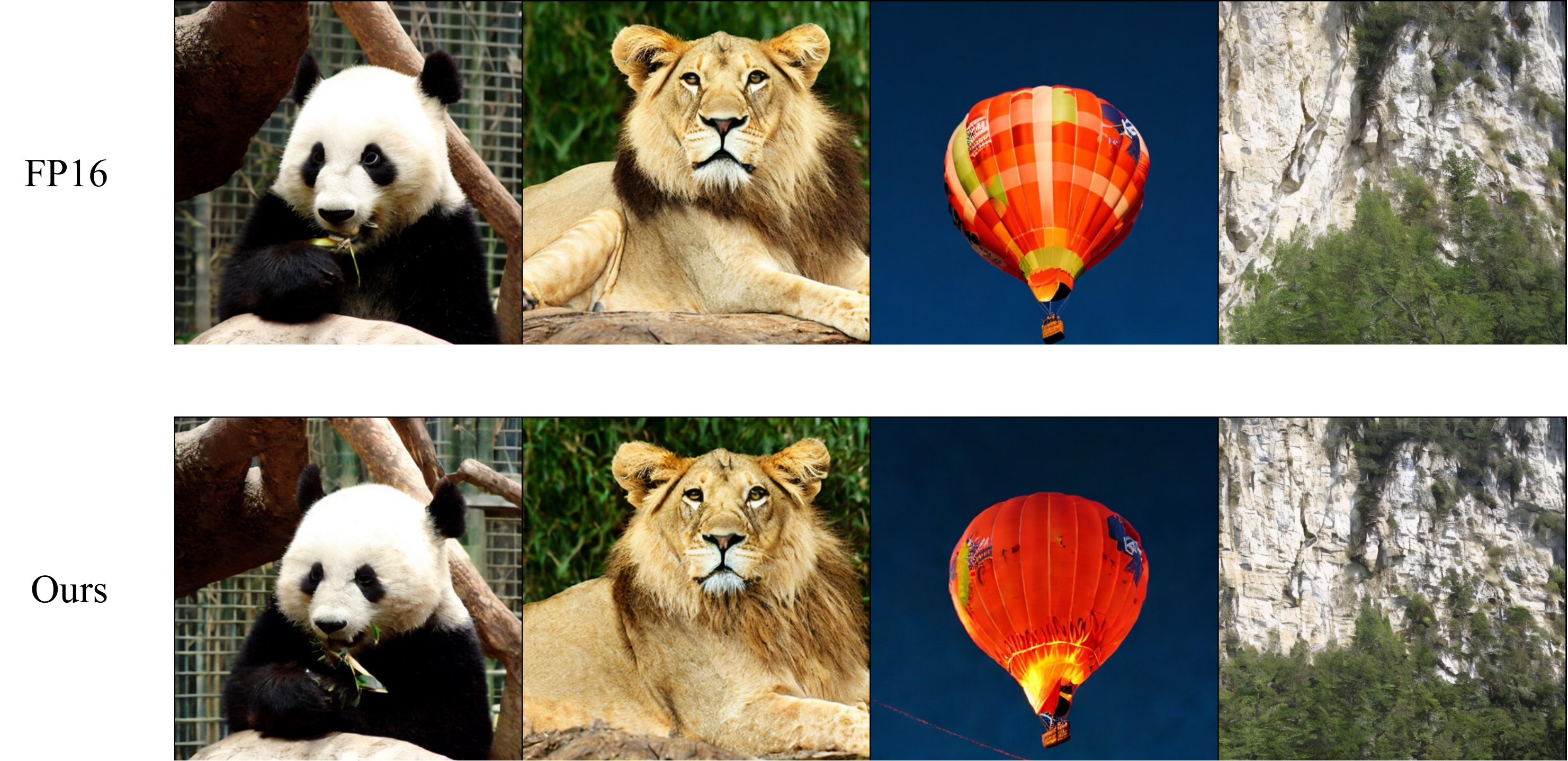}
  \caption{Quantization Performance of DiT-XL/2 on ImageNet 512$\times$512 with W4A4 setting and 50 sampling steps.}
  \label{fig:sup512}
\end{figure*}

\begin{figure*}[t]
    \centering
    \includegraphics[width=0.95\textwidth]{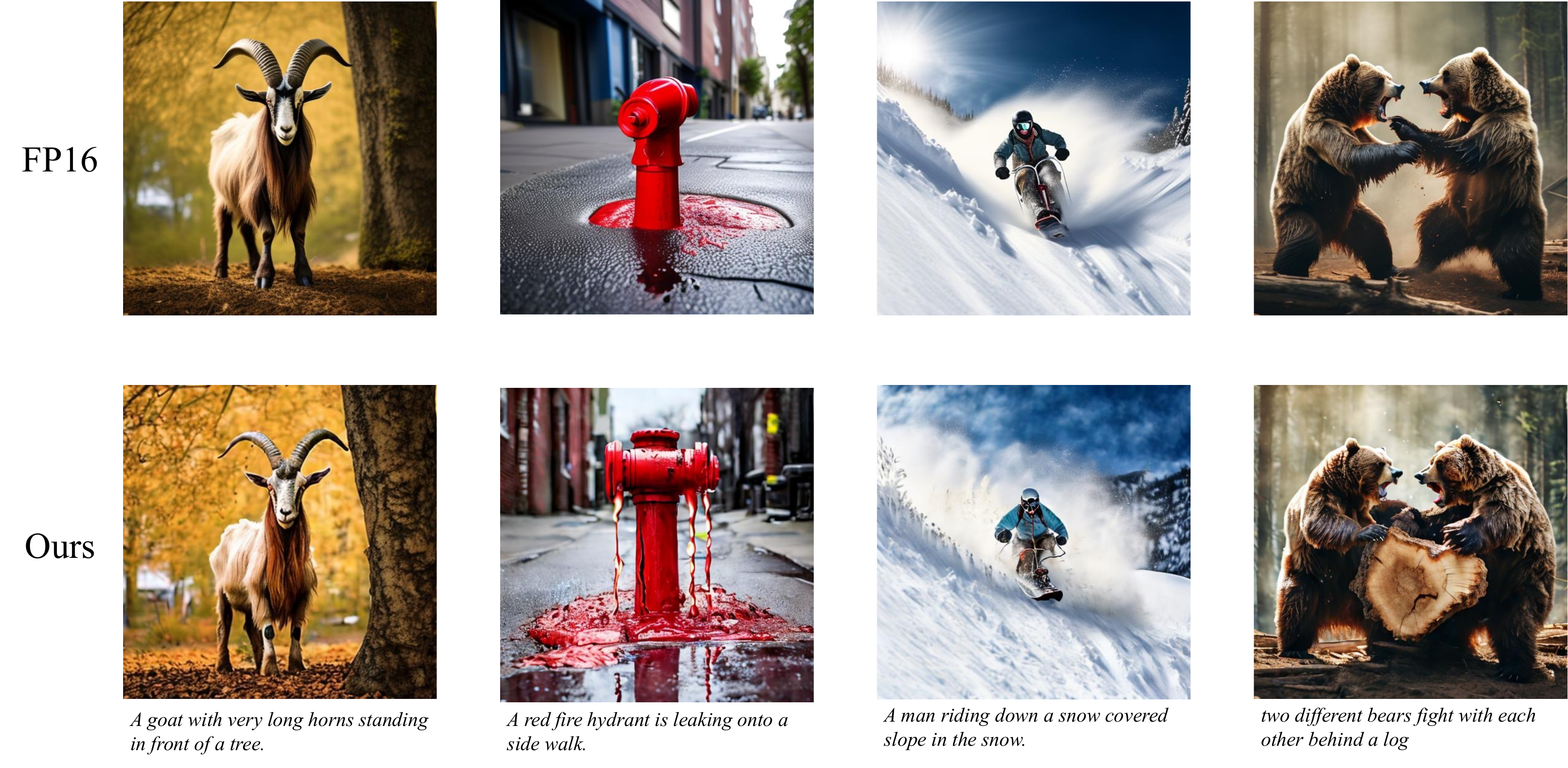}
  \caption{Quantization Performance of Pixart-$\alpha$-512 on COCO-1024 with W4A4 setting and 20 sampling steps.}
  \label{fig:sup_pixart}
\end{figure*}

\begin{figure*}[t]
    \centering
    \includegraphics[width=0.95\textwidth]{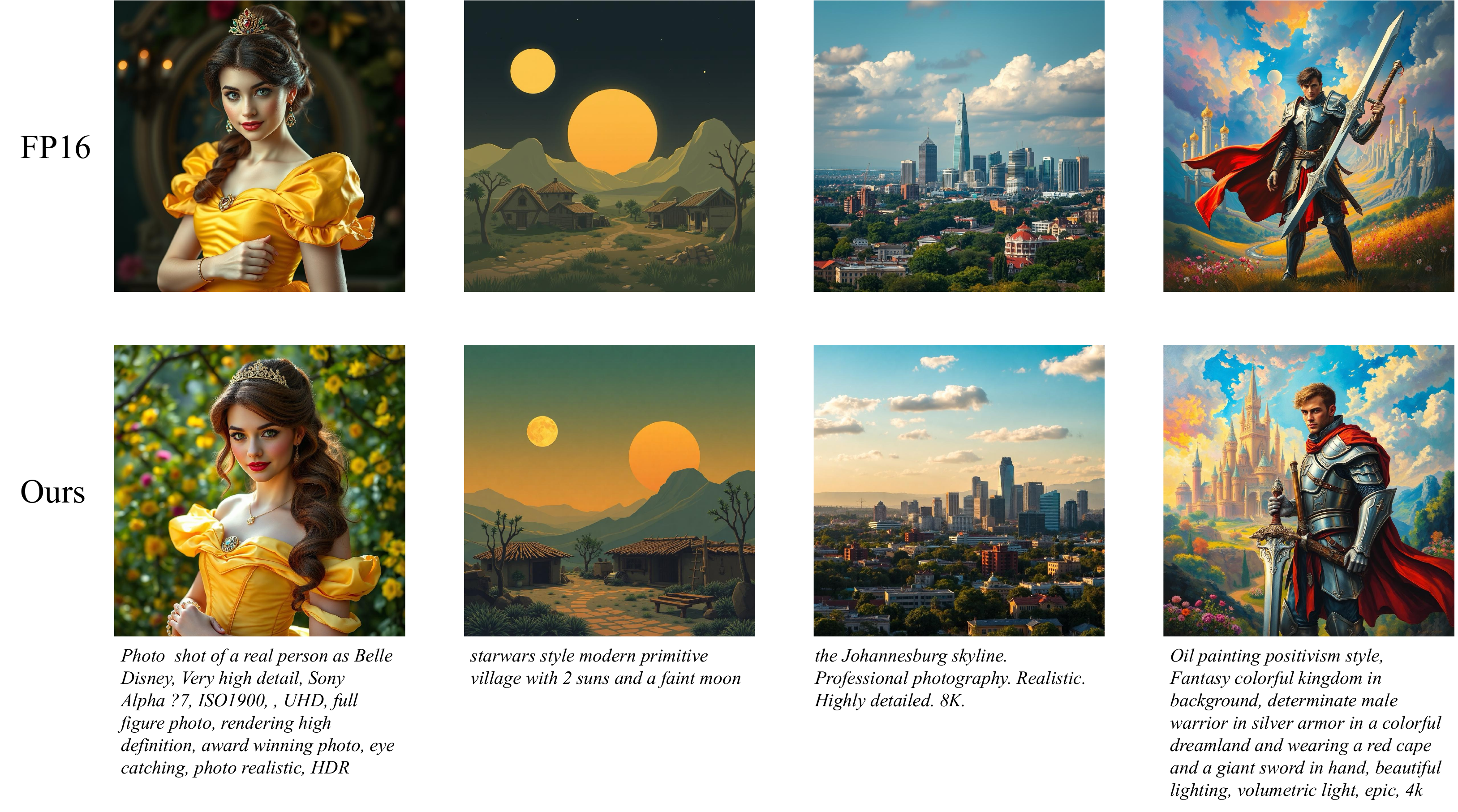}
  \caption{Quantization Performance of FLUX.1-schnell on MJHQ.}
  \label{fig:flux_visualization}
\end{figure*}

\end{document}